\documentclass[10pt,twocolumn,letterpaper]{article}

\usepackage[pagenumbers]{conference}

\usepackage{cuted} 

\usepackage{currfile} 

\usepackage{caption} 

\definecolor{cvprblue}{rgb}{0.21,0.49,0.74}
\usepackage[pagebackref,breaklinks,colorlinks,allcolors=cvprblue]{hyperref}

\usepackage{amsmath,amssymb,booktabs}
\usepackage{algorithm}
\usepackage{algpseudocode}
\usepackage{graphicx}
\usepackage{makecell}
\usepackage{xcolor}
\usepackage{booktabs}

\def\confName{CVPR}
\def\confYear{2027}

\title{CP-MOPD: Consensus Policy-Guided Multimodal Multi-Expert On-Policy Distillation}

\author{
\makebox[\textwidth][c]{\begin{tabular}{c}
{\small\bfseries
Qinxuan Wang\textsuperscript{1,2,3,\ensuremath{\dagger}}
\enspace
Shuo Tang\textsuperscript{1,2,\ensuremath{\dagger}}
\enspace
Zheyu Zhang\textsuperscript{3}
\enspace
Yijing Yang\textsuperscript{3}
\enspace
Han Shu\textsuperscript{3,*}
} \\[0.25em]
{\small\bfseries
Chuang Wang\textsuperscript{1,2,*}
\enspace
Peipei Yang\textsuperscript{1,2}
\enspace
Mingyu Zhang\textsuperscript{1,2}
\enspace
Jie Hu\textsuperscript{3}
\enspace
Shiming Xiang\textsuperscript{1,2}
} \\[0.8em]
{\normalfont
\textsuperscript{1} MAIS, Institute of Automation,
Chinese Academy of Sciences
} \\
{\normalfont
\textsuperscript{2} School of Artificial Intelligence,
University of Chinese Academy of Sciences
} \\
{\normalfont
\textsuperscript{3} Huawei Technologies Ltd.
} \\[0.5em]
{\normalfont\footnotesize
\textsuperscript{\ensuremath{\dagger}}
Equal contribution.
} \\
{\normalfont\footnotesize
Qinxuan Wang: \texttt{wqinxuan4@gmail.com}
} \\
{\normalfont\footnotesize
\textsuperscript{*}
Corresponding authors: Han Shu and Chuang Wang.
} \\
{\normalfont\footnotesize
\texttt{han.shu@huawei.com} \quad \texttt{wangchuang@ia.ac.cn}
}
\end{tabular}}
}

\begin{document}
\maketitle

\begin{abstract}
Multi-Teacher On-Policy Distillation (MOPD) transfers knowledge through supervision from domain experts on student-generated trajectories, but unreliable teacher guidance and policy conflicts among experts may hinder effective cross-domain capability integration. To address these challenges, we propose Consensus Policy-Guided Multi-Expert On-Policy Distillation (CP-MOPD), combining expertise-aware dynamic teacher selection with consensus-guided token masking. At each token position, CP-MOPD selects the expert with the strongest alignment between its expertise and teaching directions, while filtering supervision based on cross-expert teaching consistency and positive expertise alignment. This enables different experts to supervise interleaved tokens within the same student-generated trajectory, facilitating fine-grained cross-domain knowledge transfer. 
To validate our method, we construct two MLLM teachers specializing in global visual reasoning for STEM tasks and local detail recognition for fine-grained perception, respectively, enhanced with recoverable privileged visual information.
Experiments on Qwen3-VL-4B and Qwen3-VL-8B demonstrate consistent improvements over their base models in visual STEM reasoning, fine-grained visual perception, and general visual understanding. Further analysis shows that distillation performance improves even when approximately 60\% of token-level supervision is masked, highlighting the importance of supervision quality in multi-teacher on-policy distillation.
\end{abstract}

\begin{figure*}[t]
\centering
\includegraphics[width=\linewidth]{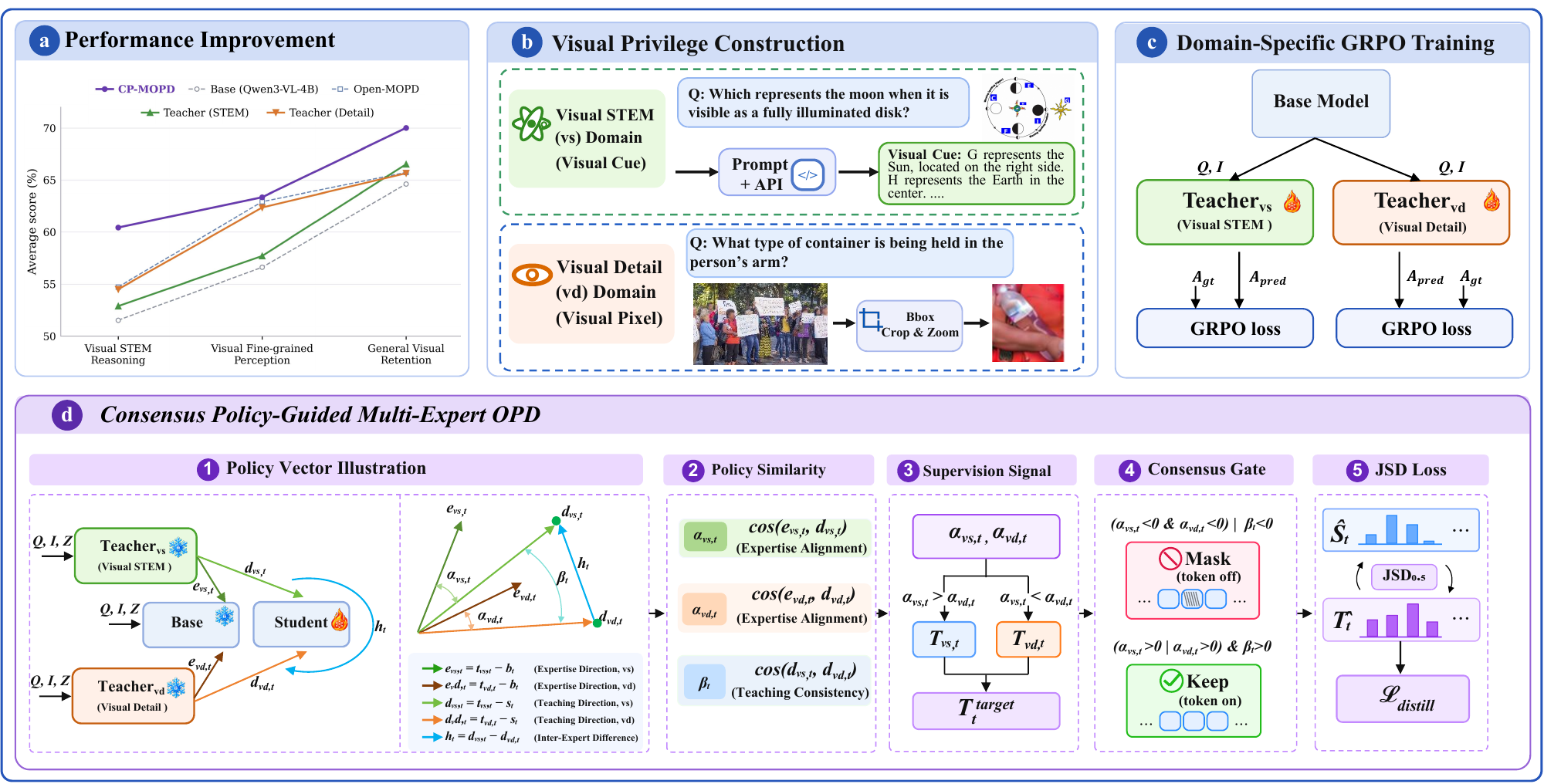}
\caption{Overview of CP-MOPD. (a) Performance improvements across three visual capability categories. (b) Construction of recoverable visual privileges, including Visual Cue and Visual Pixel. (c) Independent GRPO training of Visual STEM and Visual Detail experts. (d) Consensus-guided multi-expert on-policy distillation: expertise alignment ($\alpha$) guides token-wise teacher selection, while cross-expert teaching consistency ($\beta$) and positive expertise alignment determine token masking. JSD distillation is performed on the retained tokens.
}
\label{fig-overview}
\end{figure*}

\section{Introduction}

Reinforcement learning (RL) can develop expert models with distinct specialized capabilities through domain-specific rewards and training tasks~\cite{zhang2025r1vl,liu2025visualrft}. However, real-world tasks often involve diverse knowledge and skills, requiring models to solve problems across domains. Therefore, consolidating the knowledge and capabilities of different experts into a single student model while preserving their respective strengths has become an important research question in model post-training~\cite{schmitt2018kickstarting}.

Multi-Teacher On-Policy Distillation (MOPD) provides an effective approach to integrating the capabilities of different experts~\cite{ma2026mopd}. During training, the student generates responses under its current policy, and teachers provide token-level supervision on student-generated contexts, guiding the student to learn their predictive distributions~\cite{agarwal2024onpolicy}. Standard MOPD assigns each sample to its corresponding domain teacher, which supervises the entire generated trajectory. As multiple experts contribute to training a single student, selecting suitable teachers and effectively using their supervision signals become central to successful capability integration~\cite{open-mopd}.

However, integrating visual experts through MOPD still faces two challenges. Experts may exhibit different distributions of expertise across token positions, motivating token-wise dynamic teacher selection to identify an appropriate source of supervision for the current student. MOPD-Router~\cite{mopd-router} introduces ExpertAlign, which weights teacher signals based on the alignment between their expertise and teaching directions. When multiple teachers satisfy the alignment criterion, their supervision signals are aggregated and may contain conflicting teaching directions. Individual expertise alignment alone cannot explicitly identify such cross-expert disagreement. Therefore, it is necessary to further consider cross-expert policy consistency.

To address these challenges, we propose a consensus-guided multi-expert on-policy distillation framework that combines expertise-aware dynamic teacher selection with consensus-guided token masking. First, we evaluate the alignment between each teacher's expertise direction and teaching direction along student-generated trajectories and select the expert with the strongest expertise alignment as the source of supervision. This strategy allows different experts to supervise interleaved tokens within the same trajectory, enabling fine-grained cross-domain knowledge transfer. Furthermore, we jointly consider expertise alignment and cross-expert policy consistency to determine whether supervision at each position is accepted. A token is retained for distillation only when at least one teacher exhibits positive expertise alignment and the teaching directions of both teachers are positively aligned; supervision at all other positions is masked out. Finally, the student learns the selected teacher's predictive distribution at retained positions by minimizing Jensen-Shannon divergence (JSD), combining dynamic teacher selection with selective supervision.

To evaluate the effectiveness of our framework in multi-domain capability integration, we study visual STEM reasoning and fine-grained visual perception. The former focuses on complex reasoning grounded in global visual information, while the latter emphasizes fine-grained recognition of small objects, local attributes, and subtle visual differences. These two domains provide a concrete setting for evaluating the integration of distinct visual expertise. To further enhance the capabilities of the teacher models, we introduce domain-specific privileged information in the form of visual cues for visual STEM reasoning and pixel-level visual information for fine-grained visual perception. We build domain experts and student models based on Qwen3-VL-4B and Qwen3-VL-8B~\cite{Qwen3vl2025} and evaluate them on 12 benchmarks covering visual STEM reasoning, fine-grained visual perception, and general visual understanding. Compared with the base model, our method achieves relative improvements of 18.4\%, 12.4\%, and 8.3\% in the average scores of the three categories on the 4B model, respectively, and also improves all three category averages on the 8B model. Ablation studies further show that dynamic teacher selection and consensus-guided token masking are complementary, with their combination achieving the best average performance in all three categories. Moreover, our method improves distillation effectiveness while masking approximately 60\%--65\% of token-level supervision, supporting the value of selective supervision in multi-expert capability integration.

Our main contributions are summarized as follows:
\begin{itemize}
\item \textbf{Expertise-Aware Dynamic Teacher Selection.}
We propose a token-wise teacher selection strategy that independently selects the expert with the strongest expertise alignment for each token. By allowing different experts to supervise interleaved tokens within the same student-generated trajectory, our method enables fine-grained cross-domain knowledge transfer while mitigating expert interference.

\item \textbf{Consensus-Guided Token Masking.}
We introduce a token-level consensus mechanism that jointly considers expertise alignment and cross-expert policy consistency to filter unreliable supervision. Remarkably, our method masks 60\%--65\% of tokens while improving distillation effectiveness, demonstrating that supervision quality matters more than quantity.

\item \textbf{Consistent Cross-Domain Performance Gains.}
Extensive experiments on 12 benchmarks demonstrate substantial and balanced improvements. On Qwen3-VL-4B, our method achieves relative gains of 18.4\%, 12.4\%, and 8.3\% in visual STEM reasoning, fine-grained perception, and general visual understanding, respectively, with consistent improvements on the 8B model.

\end{itemize}

\section{Related Work}
\label{sec:related_work}

\subsection{On-Policy Knowledge Distillation}

Knowledge distillation transfers predictive behavior from a teacher or an ensemble to a student model~\cite{hinton2015distilling}.
For autoregressive models, a central challenge is the mismatch between the sequences used for training and those generated by the student at inference.
Generalized Knowledge Distillation (GKD)~\cite{agarwal2024onpolicy} addresses this issue by obtaining teacher feedback on student-generated sequences and supports different divergence objectives.
MiniLLM~\cite{gu2024minillm} studies reverse Kullback--Leibler divergence for language-model distillation, reducing the tendency of the student to assign excessive probability to regions that the teacher considers unlikely.
These approaches establish student-generated trajectories as a useful basis for transferring a teacher's behavior.
Teacher supervision can also be constructed through asymmetric conditioning: Self-Distilled Reasoner~\cite{OPSD2026} uses privileged solution information to obtain an informative teacher policy and distills its token distributions along the student's own rollouts.
Our work adopts on-policy supervision but studies how a single multimodal student can learn jointly from domain experts whose visual observations are enhanced by domain-specific privileges.

\subsection{Multi-Teacher On-Policy Distillation}

Consolidating specialized policies into a unified model has long been a goal of policy distillation.
Rusu et al.~\cite{rusu2015policy} demonstrate that multiple task-specific reinforcement-learning policies can be distilled into a single multitask policy.
For language-model post-training, MOPD~\cite{ma2026mopd} trains separate domain experts and transfers their capabilities through token-level supervision on student rollouts, assigning each example to its corresponding domain teacher.
Recent methods explore other aspects of teacher construction and supervision allocation.
PromptSD~\cite{ma2026promptsd} constructs task-specific teachers using learned soft prompts on a frozen backbone and distills them into one student over a merged training corpus.
MT-SDPO~\cite{he2026learn} uses answer verification to identify eligible teachers for individual samples and combines their feedback with self-anchors as privileged context for an exponential-moving-average self-teacher.
These methods show that multi-teacher learning depends on both the available experts and the way their supervision is constructed.

\subsection{Multi-Expert Policy Alignment}

Multi-teacher distillation aims to integrate complementary expertise by coordinating supervision from different teachers.
Prior studies explore adaptive gradient balancing~\cite{du2020agree}, teacher selection and weighting~\cite{yuan2021reinforced,yang2025mtkdrl}, and directional interference mitigation in gradient or parameter spaces~\cite{yu2020pcgrad,yadav2023ties}.
In on-policy distillation, H-OPD~\cite{yin2026hopd} employs confidence-based multimodal teacher selection, while On-Policy Delta Distillation~\cite{heo2026opd2} and $\Delta$-MOPD~\cite{sang2026deltamopd} leverage base-relative policy shifts to characterize and transfer expert knowledge.
MOPD-Router~\cite{mopd-router} introduces ExpertAlign to perform token-level teacher routing through cosine alignment between expertise and teaching directions, whereas SF-MOPD~\cite{yin2026sfmopd} mitigates capability interference through log-probability direction projection.
Building on these studies, we further combine within-expert expertise alignment with cross-expert teaching consistency to identify reliable token-level supervision under shared recoverable visual privileges.

\section{Methodology}
\label{sec:Methodology}

\subsection{Domain Expert Construction}
\label{sec:expert}

To construct domain experts with complementary visual capabilities, we initialize two models from the same base model $\mathcal{M}_b$ and independently optimize them using Group Relative Policy Optimization (GRPO) on the Visual Stem dataset $\mathcal{D}_{vs}$ and the Visual Detail dataset $\mathcal{D}_{vd}$, respectively:
\begin{equation}
\begin{aligned}
\mathcal{M}_{vs} &= \operatorname{GRPO}(\mathcal{M}_b,\mathcal{D}_{vs}),\\
\mathcal{M}_{vd} &= \operatorname{GRPO}(\mathcal{M}_b,\mathcal{D}_{vd}).
\end{aligned}
\end{equation}
Where $\mathcal{M}_{vs}$ specializes in identifying and understanding task-relevant visual cues, whereas $\mathcal{M}_{vd}$ focuses on perceiving small objects and fine-grained local visual details. Although the two experts share the same architecture and initial parameters, domain-specific reinforcement learning enables them to acquire complementary visual capabilities. We thus obtain an expert ensemble $\mathcal{E}=\{\mathcal{M}_{vs},\mathcal{M}_{vd}\}$. During subsequent distillation, both experts remain frozen, while the student model $\mathcal{M}_{\theta}$ is initialized from the same base model $\mathcal{M}_b$.

\subsection{Recoverable Visual Privileged Information}
\label{sec:privileged}

Prior studies have demonstrated that privileged supervision derived from recoverable visual information in the original image can effectively improve the learning of vision-language models \cite{VC-OPD,vicur,vision-opd}. Motivated by these findings, we employ two forms of visual privileged information, termed \textit{Visual Cue} and \textit{Visual Pixel}, tailored to the characteristics of the two visual domains.

\paragraph{Visual Cue.}

For the Visual Stem dataset, we employ an advanced vision-language model $\mathcal{M}_{adv}$ to extract task-relevant visual cues. Given an image $I$, a question $q$, and a system prompt $p_{\mathrm{cue}}$, we generate a textual description of visual cues through an API call:
\begin{equation}
z_{\mathrm{cue}} = \mathcal{M}_{adv}(I,q,p_{\mathrm{cue}}).
\end{equation}

The prompt instructs the model to describe only the key visual evidence relevant to the question, such as object attributes, spatial locations, and inter-object relationships, while explicitly excluding the final answer and the model's reasoning process. In this way, Visual Cue transforms implicit visual information in the original image into explicit textual evidence that facilitates task-relevant visual understanding.

\paragraph{Visual Pixel.}
For the Visual Detail dataset, we directly adopt the fine-grained visual question-answering data released with Vision-OPD~\cite{vision-opd}. Each sample contains a question-answer pair and an associated localized image region from the original image $I$. We use the provided region to obtain the Visual Pixel privilege $z$. By highlighting and magnifying local visual details already present in the original image, Visual Pixel provides clearer visual evidence for fine-grained visual understanding.

Visual Cue and Visual Pixel enhance task-relevant visual information through textual descriptions and local image regions, respectively. Both forms of privileged information are derived from recoverable content in the original image and are tailored to their corresponding visual domains. 

During subsequent on-policy distillation, the privileged information is determined by the domain of each training sample. For a given sample, all experts and the shared base model receive the same privileged information, whereas the student only observes the original image and question. This design ensures consistent input conditions for multi-expert policy comparison and facilitates the transfer of domain-specific visual capabilities into a unified student model.

\subsection{Multi-Expert Policy Consensus}
\label{sec:policy-consensus}

To effectively integrate policy knowledge from experts specializing in different visual domains, we propose a multi-expert consensus mechanism based on policy directional consistency. By modeling each expert's domain-specific expertise direction and its teaching direction relative to the student, our mechanism jointly evaluates expertise alignment and cross-expert policy consistency to identify reliable token-level distillation signals. For each retained token, the expert with the highest expertise alignment is dynamically selected to provide the complete supervision signal.

\subsubsection{Policy Distribution Definition}
\label{sec:policy-distribution}

Given a sample $(x,z,g)$, where $x=(I,q)$ is the original image-question pair, $z$ denotes visual privileged information, and $g\in\{vs,vd\}$ is the domain label, the student samples a response $y\sim\pi_{\mathrm{roll}}(\cdot\mid x)$ using only $x$. Conditioned on the same student-generated prefix $y_{<t}$, we define the next-token distributions as
\begin{equation}
\begin{aligned}
S_t(v) &= \pi_\theta(v\mid x,y_{<t}),\\
T_{i,t}(v) &= \pi_{\phi_i}(v\mid x,z,y_{<t}),\\
B_t(v) &= \pi_b(v\mid x,z,y_{<t}),
\end{aligned}
\label{eq:policy-distribution}
\end{equation}
where $v\in\mathcal V$ and $i\in\{vs,vd\}$. Both experts and the shared base model evaluate student-generated trajectories via teacher forcing under the same privileged context. Their parameters remain frozen, while only the student is updated.

\subsubsection{Policy Direction Modeling}
\label{sec:policy-direction}

To characterize the policy adjustment directions of different domain experts, we construct a shared comparison space using the top-$k$ tokens with the highest probabilities under the student policy, where $k=16$. We extract the corresponding log-probability vectors of the student, each expert, and the shared base model, denoted by $\mathbf{s}_t$, $\mathbf{t}_{i,t}$, and $\mathbf{b}_t$, respectively. All probabilities are normalized over the full vocabulary, and no renormalization is performed after selecting the top-$k$ tokens. Based on these representations, we define three policy directions:
\begin{equation}
\begin{aligned}
\mathbf e_{i,t} &= \mathbf t_{i,t}-\mathbf b_t,\\
\mathbf d_{i,t} &= \mathbf t_{i,t}-\mathbf s_t,\\
\mathbf h_t &= \mathbf d_{vs,t}-\mathbf d_{vd,t}.
\end{aligned}
\label{eq:policy-directions}
\end{equation}
Where $\mathbf e_{i,t}$ represents the \textit{Expertise Direction}, which measures the policy shift of expert $i$ relative to the shared base model and captures the changes induced by domain-specific reinforcement learning. The \textit{Teaching Direction} $\mathbf d_{i,t}$ characterizes the policy correction suggested by expert $i$ relative to the current student. Furthermore, $\mathbf h_t$ denotes the \textit{Inter-Expert Difference}, which quantifies the discrepancy between the teaching directions of the two domain experts and reflects their disagreement on how the student policy should be adjusted. Since all experts and the shared base model are conditioned on identical privileged inputs, these directions can be compared within a unified log-probability space.

\subsubsection{Consensus-Based Policy Selection}
\label{sec:consensus-selection}

To establish multi-expert policy consensus, we evaluate the reliability of supervision signals from two complementary perspectives: expertise alignment and cross-expert teaching consistency. Specifically, we compute the cosine similarity between the expertise and teaching directions for each expert, as well as the cosine similarity between the teaching directions of the two experts:
\begin{equation}
\begin{aligned}
\alpha_{vs,t} &= \cos(\mathbf e_{vs,t},\mathbf d_{vs,t}),\\
\alpha_{vd,t} &= \cos(\mathbf e_{vd,t},\mathbf d_{vd,t}),\\
\beta_t &= \cos(\mathbf d_{vs,t},\mathbf d_{vd,t}).
\end{aligned}
\label{eq:policy-similarity}
\end{equation}
Where, $\alpha_{vs,t}$ and $\alpha_{vd,t}$ measure the degree of expertise alignment for the two domain experts, respectively, while $\beta_t$ quantifies the consistency of their proposed policy adjustments relative to the current student. Based on these similarities, we introduce a token-level consensus gate:
\begin{equation}
m_t=
\mathbb I\left[\max(\alpha_{vs,t},\alpha_{vd,t})>0\right]
\cdot\mathbb I\left[\beta_t>0\right].
\label{eq:consensus-gate}
\end{equation}
Where, $m_t\in\{0,1\}$ is a binary consensus gate at token position $t$. A token is retained for distillation only when at least one expert exhibits positive alignment between its teaching and expertise directions, and the teaching directions of both experts are positively aligned. Otherwise, the distillation supervision at that position is masked out.

For each retained token, we further compare the expertise alignment scores of the two experts and select the expert with higher alignment to provide the supervision signal. In the case of equal alignment scores, we use the expert corresponding to the sample's source domain as the supervising expert:
\begin{equation}
T_t^{\mathrm{target}}(v)=
\begin{cases}
T_{vs,t}(v), & \alpha_{vs,t}>\alpha_{vd,t},\\
T_{vd,t}(v), & \alpha_{vd,t}>\alpha_{vs,t},\\
T_{c,t}(v), & \alpha_{vs,t}=\alpha_{vd,t},
\end{cases}
\label{eq:expert-selection}
\end{equation}
Where, $T_t^{\mathrm{target}}$ denotes the target distribution provided by the selected expert, and $c\in\{vs,vd\}$ denotes the sample's source-domain label, which is used to determine the supervising expert only when both experts have equal expertise alignment scores. Unlike similarity-weighted aggregation of multiple experts, our mechanism uses expertise alignment solely for expert selection, without mixing the probability distributions of different experts~\cite{mopd-router}, thereby preserving the integrity of each selected expert's supervision signal. Meanwhile, different token positions can be supervised by different domain experts, allowing the student to flexibly integrate cross-domain policy knowledge within the same generated trajectory without being restricted to the sample's source domain. In this way, our method performs token-level dynamic knowledge distillation guided by multi-expert policy consensus.

\subsubsection{Loss Function}
\label{sec:loss-function}

Based on the token-level consensus gate and dynamic expert selection mechanism, we adopt Jensen-Shannon Divergence (JSD) as the distillation objective. The token-level consensus gate determines which positions contribute to the loss, while the dynamically selected expert provides the target distribution for each retained token. The overall distillation objective is defined as
\begin{equation}
\mathcal{L}_{\mathrm{distill}} = \frac{\sum_{t=1}^{T}m_t\,\operatorname{JSD}_{0.5}(\hat{S}_t,\hat{T}_t)}{\max(1,\sum_{t=1}^{T}m_t)}.
\label{eq:distillation-loss}
\end{equation}
Where $\hat{S}_t$ and $\hat{T}_t$ denote the student and selected expert distributions over the student top-100 tokens, with the remaining probability mass aggregated into a tail bucket without renormalization. $\operatorname{JSD}_{0.5}$ denotes the symmetric JSD with a mixing coefficient of $0.5$. The gate $m_t$ determines whether a token contributes to the loss, while the selected expert provides its supervision.

\section{Experiments}

\subsection{Datasets}
\label{sec:datasets}

Training Datasets.
We use two training datasets to develop complementary domain experts, each comprising 6k samples. For Visual STEM, we randomly sample 6k examples from ViRL39K~\cite{wang2025vlrethinker}, and generate task-relevant visual cues for these samples. For Visual Detail, we use 6k fine-grained visual question-answering examples from the dataset released with Vision-OPD~\cite{vision-opd}; these examples focus on small objects and localized visual attributes and are accompanied by corresponding pixel-level privileged visual information.

Evaluation Datasets.
We evaluate on 12 benchmarks across three categories: visual STEM reasoning (MathVista\_MINI~\cite{lu2024mathvista}, MathVision\_MINI~\cite{wang2024mathvision}, MathVerse\_MINI~\cite{zhang2024mathverse}, WeMath~\cite{qiao2025wemath}, and DynaMath~\cite{zou2025dynamath}), fine-grained visual perception (VStarBench~\cite{wu2024vstar}, ZoomBench\_MCQ~\cite{wei2026zoombench}, and HRBench4K~\cite{wang2025hrbench}), and general visual retention (MMMU\_Pro\_V~\cite{yue2025mmmupro}, AI2D\_TEST~\cite{kembhavi2016ai2d}, CV-Bench-2D~\cite{tong2024cambrian}, and MMStar~\cite{chen2024we}). For each category, we report the arithmetic mean of the corresponding benchmark scores.

\subsection{Comparison with advanced methods}
\label{sec:comparison}

\begin{table*}[t]
\centering
\setlength{\tabcolsep}{2pt}
\renewcommand{\arraystretch}{1.15}
\caption{Comparison with open-weight model baselines and post-training methods across visual STEM reasoning, visual fine-grained perception, and general visual retention benchmarks. For post-training methods, all methods use Qwen3-VL-Instruct as the base model. The subscript ``$_{\mathrm{m}}$'' denotes the MINI version. Best and second-best results are highlighted in bold and underlined, respectively.}
\resizebox{\textwidth}{!}{%
\begin{tabular}{l|cccccc|cccc|ccccc}
\toprule
& \multicolumn{6}{c|}{Visual STEM Reasoning}
& \multicolumn{4}{c|}{Visual Fine-grained Perception}
& \multicolumn{5}{c}{General Visual Retention} \\
\midrule
Model
& MathVista$_{\mathrm{m}}$
& MathVision$_{\mathrm{m}}$
& MathVerse$_{\mathrm{m}}$
& WeMath
& DynaMath
& \textbf{Avg.}
& VStarB
& ZoomB-MCQ
& HRB-4K
& \textbf{Avg.}
& MMMU$_{\mathrm{Pro}}^{\mathrm{V}}$
& AI2D$_{\mathrm{Test}}$
& CVB-2D
& MMStar
& \textbf{Avg.} \\
\midrule

\multicolumn{16}{c}{Open-Weight Model Baselines} \\
\midrule
Idefics3-8B-Llama3 & 57.10 & 13.16 & 15.10 & 11.14 & 30.02 & 25.30 & 63.87 & 42.90 & 55.62 & 54.13 & 13.76 & 76.17 & 65.17 & 55.20 & 52.58 \\
InternVL3\_5-8B & 70.60 & 33.55 & 44.54 & 37.81 & 56.15 & 48.53 & 55.50 & 38.87 & 59.50 & 51.29 & 38.90 & 80.51 & 77.68 & 65.20 & 65.57 \\
InternVL3\_5-14B & 68.60 & 39.14 & 46.95 & 42.48 & 61.10 & 51.65 & 62.83 & 44.03 & 64.25 & 57.04 & 42.25 & 82.77 & 80.24 & 66.40 & 67.92 \\
InternVL3\_5-30B-A3B & 73.30 & 35.86 & 47.97 & 39.62 & 62.91 & 51.93 & 54.45 & 47.74 & 67.12 & 56.44 & 40.40 & 83.68 & 78.44 & 67.93 & 67.61 \\
InternVL3\_5-38B & 74.20 & 40.79 & 50.00 & 43.14 & 65.97 & 54.82 & 74.87 & 50.97 & 71.38 & 65.74 & 47.28 & 85.20 & 79.59 & 69.13 & 70.30 \\
\midrule

\multicolumn{16}{c}{Post-Training Method Baselines} \\
\midrule

Qwen3-VL-4B (base) & 73.00 & 40.79 & 31.09 & 47.90 & 64.83 & 51.52 & 67.02 & 41.45 & 61.37 & 56.61 & 29.31 & 83.84 & 77.80 & 67.53 & 64.62 \\

Vision-OPD & 74.20 & 42.11 & 50.25 & 45.52 & 64.89 & 55.39 & 74.87 & 41.61 & 66.13 & 60.87 & 40.35 & 82.45 & 78.77 & 65.07 & 66.66 \\

Open-MOPD & \underline{76.20} & \textbf{45.39} & 33.12 & 52.86 & 66.05 & 54.72 & \underline{75.92} & \textbf{44.84} & 68.00 & \underline{62.92} & 31.04 & 84.07 & 78.92 & 68.87 & 65.73 \\

MOPD-Router & 75.40 & 44.08 & \textbf{58.25} & \underline{56.48} & 62.04 & \underline{59.25} & 73.30 & 43.39 & 67.75 & 61.48 & \underline{42.89} & 84.20 & \textbf{80.02} & 69.13 & \underline{69.06} \\

GRPO (mix) & 72.60 & 42.76 & 31.47 & 50.00 & 64.73 & 52.31 & 68.06 & 42.74 & 65.62 & 58.81 & 30.00 & 84.81 & 79.02 & 69.87 & 65.93 \\

Teacher (visual stem) & 75.50 & 42.43 & 32.49 & 49.71 & 64.29 & 52.88 & 66.49 & 41.61 & 65.00 & 57.70 & 31.62 & \textbf{85.04} & 77.89 & \textbf{71.53} & 66.52 \\

Teacher (visual detail) & 76.00 & 43.42 & 32.23 & 54.48 & \underline{66.39} & 54.50 & 73.82 & \underline{44.52} & \underline{68.75} & 62.36 & 29.94 & 84.42 & 78.96 & 69.27 & 65.65 \\

OPSD (mix) & 75.50 & 38.49 & 51.52 & 45.14 & 64.51 & 55.03 & \textbf{76.96} & 41.13 & 65.75 & 61.28 & 40.87 & 82.90 & 78.90 & 68.67 & 67.84 \\

\textbf{CP-MOPD} & \textbf{77.90} & \underline{45.07} & \underline{56.22} & \textbf{57.81} & \textbf{68.08} & \textbf{61.02} & \underline{75.92} & 44.19 & \textbf{70.75} & \textbf{63.62} & \textbf{44.91} & \underline{84.94} & \underline{79.91} & \underline{70.13} & \textbf{69.97} \\
\midrule

Qwen3-VL-8B (base) & 77.20 & 45.39 & 36.68 & 53.71 & 67.25 & 56.05 & 71.73 & 43.39 & 65.75 & 60.29 & 40.17 & 84.91 & 78.24 & 70.67 & 68.50 \\

Vision-OPD & 75.70 & 42.11 & 55.33 & 51.05 & \underline{69.20} & 58.68 & \underline{76.96} & 39.84 & 69.25 & 62.02 & \underline{49.02} & 83.74 & 78.23 & 70.53 & 70.38 \\

Open-MOPD & 77.30 & 44.74 & 36.93 & 55.14 & 67.01 & 56.22 & 73.30 & \underline{44.68} & 67.00 & 61.66 & 35.61 & 85.40 & 79.69 & 69.80 & 67.63 \\

MOPD-Router & 75.10 & 40.46 & \underline{59.01} & 59.43 & 66.91 & 60.18 & 72.25 & 43.55 & 63.75 & 59.85 & 45.38 & 83.91 & 78.75 & 67.13 & 68.79 \\

GRPO (mix) & \underline{77.50} & 44.41 & 37.82 & \underline{61.43} & 66.75 & 57.58 & 71.73 & \textbf{46.70} & {70.00} & \underline{62.81} & 35.84 & 85.30 & 79.45 & \underline{71.27} & 67.97 \\

Teacher (visual stem) & 76.40 & 45.07 & 35.79 & 56.57 & 66.73 & 56.11 & 71.72 & 43.55 & 66.38 & 60.55 & 36.82 & 85.27 & 80.19 & 70.60 & 68.22 \\

Teacher (visual detail) & 74.60 & \textbf{48.36} & 35.53 & 56.10 & 67.66 & 56.45 & 71.74 & 43.71 & 67.88 & 61.11 & 35.43 & \underline{85.62} & 80.07 & 69.33 & 67.61 \\

OPSD (mix) & 77.40 & \textbf{48.36} & 55.84 & 54.10 & 68.30 & \underline{60.80} & \underline{76.96} & 40.65 & \underline{70.12} & 62.58 & 48.44 & 84.29 & \underline{80.22} & 70.13 & \underline{70.77} \\

\textbf{CP-MOPD} & \textbf{78.50} & \underline{47.04} & \textbf{63.20} & \textbf{61.71} & \textbf{69.72} & \textbf{64.03} & \textbf{77.49} & 44.52 & \textbf{70.60} & \textbf{64.20} & \textbf{50.29} & \textbf{86.17} & \textbf{81.69} & \textbf{73.67} & \textbf{72.96} \\
\bottomrule
\end{tabular}%
}
\label{tab-main_results}
\end{table*}

As shown in Table~\ref{tab-main_results}, we compare CP-MOPD with advanced open-weight vision-language models and representative post-training methods. The open-weight baselines include Idefics3~\cite{Idefics3} and InternVL3.5~\cite{Internvl3.5} models of different scales. The post-training baselines include Vision-OPD~\cite{vision-opd}, Open-MOPD~\cite{open-mopd}, MOPD-Router~\cite{mopd-router}, GRPO~\cite{GRPO2024} with mixed-domain training, independently trained domain experts by GRPO, and OPSD~\cite{OPSD2026} with mixed-domain training. For post-training comparisons, we use Qwen3-VL-4B/8B-Instruct~\cite{Qwen3vl2025} as the corresponding base models. We evaluate all methods across three capability categories: visual STEM reasoning, fine-grained visual perception, and general visual retention.
For fair comparison, thinking mode is disabled for all models during evaluation. Note that the official InternVL3.5 report~\cite{Internvl3.5} enables thinking mode by default, which may lead to differences in the reported results.

As shown in Table~\ref{tab-main_results}, CP-MOPD achieves the highest average performance across visual STEM reasoning, fine-grained visual perception, and general visual retention at both the 4B and 8B model scales. Taking the 4B model as an example, CP-MOPD improves the average scores in these three categories by 9.50, 7.01, and 5.35 percentage points over the base model, respectively. Compared with the better-performing of the two independently trained domain experts in each category, CP-MOPD further achieves improvements of 6.52, 1.26, and 3.45 points, respectively, demonstrating that the unified student can surpass individual domain experts. Furthermore, compared with other post-training methods, CP-MOPD outperforms MOPD-Router by 1.77 points on visual STEM reasoning, Open-MOPD by 0.70 points on fine-grained visual perception, and MOPD-Router by 0.91 points on general visual retention. These results demonstrate that CP-MOPD effectively integrates complementary domain expertise, improving both visual reasoning and fine-grained perception while further enhancing general visual understanding, thereby achieving more balanced cross-domain capability improvements.

Open-MOPD~\cite{open-mopd} primarily addresses cross-domain optimization imbalance through token-share balancing and dynamic training budget allocation, but retaining domain-based fixed teacher routing. MOPD-Router~\cite{mopd-router} weights and aggregates teacher signals based on expertise alignment without explicitly considering cross-expert teaching conflicts. In contrast, CP-MOPD enables fine-grained token-wise teacher selection and filters unreliable supervision through cross-expert teaching consistency, thereby improving supervision quality and distillation effectiveness.

\subsection{Ablation Experiments}
\label{sec:ablation}

\begin{table*}[t]
\centering
\setlength{\tabcolsep}{2pt}
\renewcommand{\arraystretch}{1.15}
\caption{The ablation experiment results of CP-MOPD. The subscript ``$_{\mathrm{m}}$'' denotes the MINI version. The best and second-best results are highlighted in bold and underlined, respectively.}
\resizebox{\textwidth}{!}{\begin{tabular}{l|cccccc|cccc|ccccc}
\toprule
& \multicolumn{6}{c|}{Visual STEM Reasoning} & \multicolumn{4}{c|}{Visual Fine-grained Perception} & \multicolumn{5}{c}{General Visual Retention} \\
\midrule
Model & MathVista$_{\mathrm{m}}$ & MathVision$_{\mathrm{m}}$ & MathVerse$_{\mathrm{m}}$ & WeMath & DynaMath & \textbf{Avg.} & VStarB & ZoomB-MCQ & HRB-4K & \textbf{Avg.} & MMMU$_{\mathrm{Pro}}^{\mathrm{V}}$ & AI2D$_{\mathrm{Test}}$ & CVB-2D & MMStar & \textbf{Avg.} \\
\midrule

Qwen3-VL-4B (base) & 73.00 & 40.79 & 31.09 & 47.90 & 64.83 & 51.52 & 67.02 & 41.45 & 61.37 & 56.61 & 29.31 & 83.84 & 77.80 & 67.53 & 64.62 \\
GRPO (teacher$_{\mathrm{vs}}$) & 75.50 & 42.43 & 32.49 & 49.71 & 64.29 & 52.88 & 66.49 & 41.61 & 65.00 & 57.70 & 31.62 & \underline{85.04} & 77.89 & \textbf{71.53} & 66.52 \\
GRPO (teacher$_{\mathrm{vd}}$) & 76.00 & 43.42 & 32.23 & \underline{54.48} & 66.39 & 54.50 & 73.82 & 44.52 & 68.75 & 62.36 & 29.94 & 84.42 & 78.96 & 69.27 & 65.65 \\
GRPO (mix) & 72.60 & 42.76 & 31.47 & 50.00 & 64.73 & 52.31 & 68.06 & 42.74 & 65.62 & 58.81 & 30.00 & 84.81 & 79.02 & 69.87 & 65.93 \\
\midrule

OPSD (visual cue) & 75.50 & 40.46 & 52.41 & 46.48 & 64.33 & 55.84 & 68.59 & 37.90 & 64.88 & 57.12 & 41.50 & 83.26 & 79.03 & 67.53 & 67.83 \\
OPSD (visual pixel) & 75.10 & 40.13 & 52.54 & 45.05 & 63.73 & 55.31 & 75.39 & 42.58 & 66.50 & 61.49 & 40.35 & 82.77 & 77.05 & 66.33 & 66.63 \\
OPSD (mix) & 75.50 & 38.49 & 51.52 & 45.14 & 64.51 & 55.03 & \textbf{76.96} & 41.13 & 65.75 & 61.28 & 40.87 & 82.90 & 78.90 & 68.67 & 67.84 \\

GRPO+OPSD (visual cue) & 76.20 & 40.79 & \textbf{57.61} & 52.19 & 65.19 & 58.40 & 73.30 & 38.06 & 64.75 & 58.70 & 41.33 & 84.36 & 78.62 & 69.73 & 68.51 \\
GRPO+OPSD (visual pixel) & 75.40 & 41.12 & 54.82 & 52.57 & 65.75 & 57.93 & \underline{75.92} & \textbf{45.81} & 69.12 & \textbf{63.62} & 42.83 & 83.68 & 78.40 & 68.00 & 68.23 \\
\midrule

MOPD & 74.80 & 44.74 & 55.33 & 52.38 & 65.47 & 58.54 & 74.39 & 44.45 & 69.62 & 62.82 & 43.12 & 84.65 & 77.72 & 68.27 & 68.44 \\
+teacher select & 75.80 & 41.78 & 55.46 & \textbf{57.81} & \underline{67.82} & 59.73 & 74.35 & 44.35 & 69.38 & 62.69 & \underline{44.74} & \underline{85.04} & 79.38 & 69.33 & 69.62 \\
+token mask & \textbf{78.30} & \textbf{45.39} & \underline{57.36} & 53.81 & 67.31 & \underline{60.43} & 74.87 & \underline{45.32} & \underline{69.87} & \underline{63.35} & 44.10 & \textbf{85.46} & \textbf{80.20} & 69.27 & \underline{69.76} \\
\textbf{+teacher select+token mask (Ours)} & \underline{77.90} & \underline{45.07} & 56.22 & \textbf{57.81} & \textbf{68.08} & \textbf{61.02} & \underline{75.92} & 44.19 & \textbf{70.75} & \textbf{63.62} & \textbf{44.91} & 84.94 & \underline{79.91} & \underline{70.13} & \textbf{69.97} \\
\midrule
Ours without $\beta$ & 75.80 & 44.08 & 57.23 & 55.52 & 68.24 & 60.18 & 75.44 & 43.87 & 69.25 & 62.85 & 44.91 & 85.04 & 79.51 & 69.93 & 69.85 \\
Ours without $\alpha$ & 77.60 & 41.12 & 56.22 & 55.52 & 67.11 & 59.51 & 75.39 & 44.03 & 69.75 & 63.06 & 44.39 & 84.59 & 79.21 & 69.00 & 69.30 \\

\bottomrule
\end{tabular}}
\label{tab-ablation}
\end{table*}

To evaluate the effectiveness of CP-MOPD, we conduct ablation studies on domain-specific expert training, recoverable visual privileged information, and multi-expert policy consensus. The results are presented in Table~\ref{tab-ablation}.

The effect of domain-specific expert training. GRPO-trained experts exhibit distinct strengths in their respective domains, while mixed-domain training does not consistently achieve balanced improvements across domains. This suggests that independent expert training helps develop complementary domain capabilities for subsequent multi-expert knowledge integration.

The effect of visual privileged information. Visual Cue and Visual Pixel exhibit complementary advantages across visual tasks, while simply mixing them does not consistently improve performance. Furthermore, using domain-specific GRPO-trained experts as OPSD teachers yields additional gains, indicating that domain expertise and privileged visual supervision are complementary.

The effect of teacher selection and token masking. Teacher selection helps preserve general visual capabilities, while token masking provides more consistent improvements across domains. Combining both mechanisms achieves the best average performance across all evaluation domains. These results suggest that expertise-aware teacher selection and cross-expert consensus-based token filtering jointly mitigate knowledge interference and enable more balanced cross-domain knowledge transfer.

We further investigate the two masking constraints based on expertise alignment ($\alpha$) and cross-expert teaching consistency ($\beta$), while keeping the dynamic teacher selection strategy unchanged. Removing either constraint reduces the average performance across all three evaluation categories, indicating that both are important for identifying reliable supervision signals. Specifically, the $\alpha$ constraint filters supervision lacking positive expertise alignment, while the $\beta$ constraint further excludes tokens with conflicting teaching directions across experts. These complementary constraints jointly improve the reliability of token-level supervision.

\subsection{Token Masking Analysis}
\label{sec:token-masking}

\begin{figure}[t]
\centering
\includegraphics[width=\linewidth]{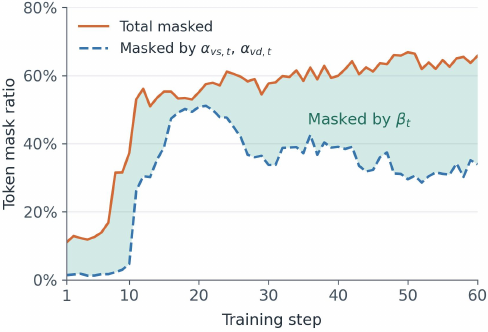}

\caption{
Token masking ratios during training. The orange solid line denotes the overall masking ratio, the blue dashed line represents tokens filtered by expertise alignment ($\alpha$), and the green shaded region indicates additional tokens filtered by cross-expert teaching consistency ($\beta$).
}
\label{fig-mask}
\end{figure}

\begin{figure*}[t]
    \centering
    \includegraphics[width=\linewidth]{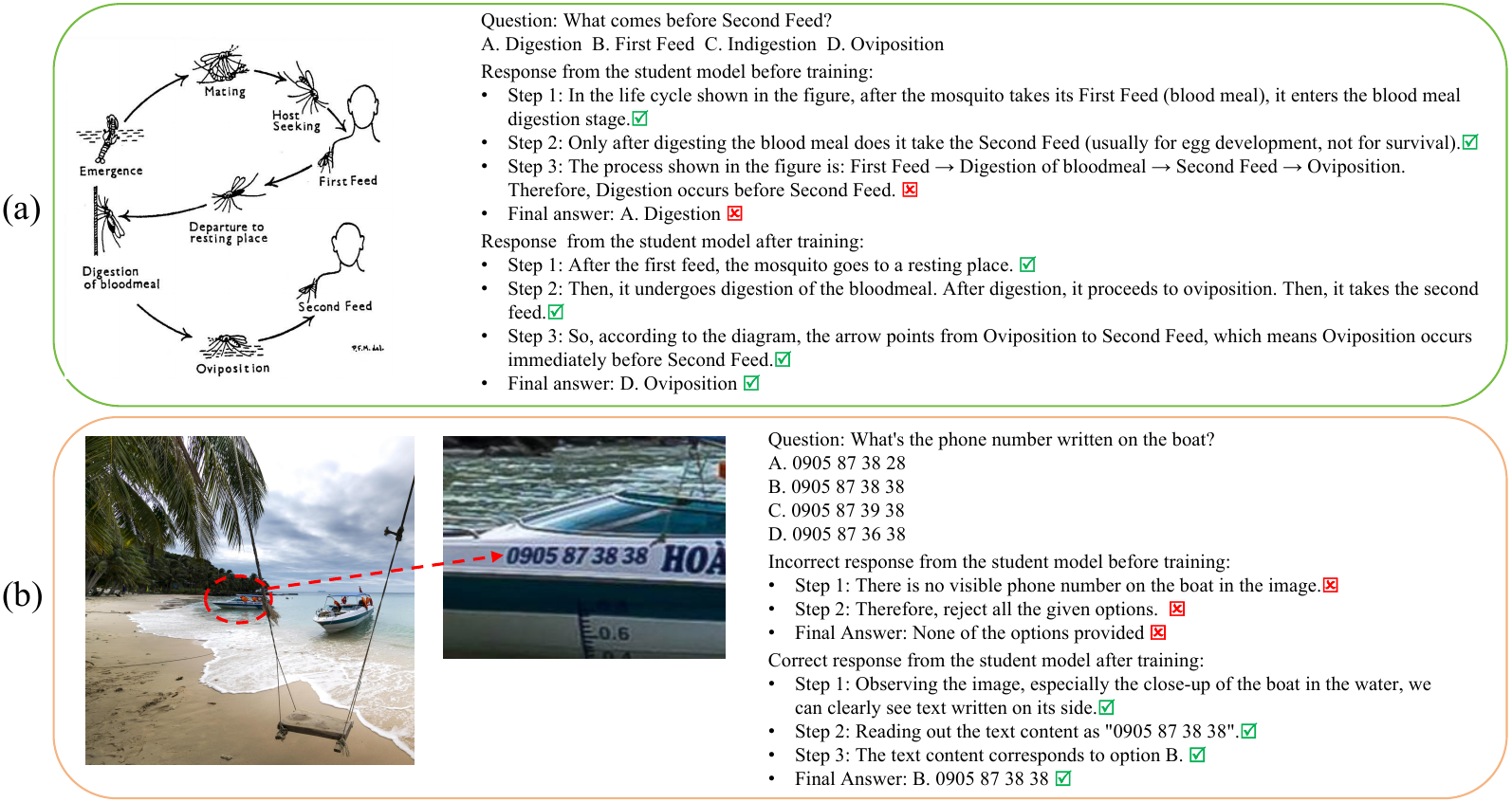}
    \caption{
    Visualization of capability enhancement across different domains. (a) Improvement in visual STEM reasoning. (b) Improvement in fine-grained visual perception.
    }
    \label{fig-sample}
\end{figure*}

To analyze the multi-expert consensus mechanism during training, we investigate the token masking ratios induced by different constraints.

As shown in Fig.~\ref{fig-mask}, the overall masking ratio increases rapidly during early training and stabilizes at approximately 60\%--65\%. The masking ratio induced by expertise alignment ($\alpha$) reaches approximately 50\% around the 20th training step, before gradually decreasing and stabilizing at 30\%--40\%. The gap between these two ratios represents additional tokens filtered by cross-expert teaching consistency ($\beta$), indicating that experts may still disagree on policy adjustments even when their teaching directions align with their respective expertise.

Despite masking approximately 60\% of the tokens, CP-MOPD still improves the student model’s average performance across the three evaluation domains. This suggests that filtering out unreliable or conflicting supervisory signals can enhance distillation effectiveness, highlighting that the quality of supervisory signals matters more than their quantity.

\subsection{Visualization of Capability Enhancement Across Different Domains}
\label{sec:capability_visualization}

To qualitatively illustrate the effectiveness of our multi-expert on-policy distillation framework, we present representative examples from visual STEM reasoning and fine-grained visual perception. As shown in Fig.~\ref{fig-sample}, we compare the student's reasoning processes and predictions before and after distillation to demonstrate capability improvements across different visual domains.

As illustrated in Fig.~\ref{fig-sample}(a), the visual STEM task requires identifying the stage immediately preceding Second Feed in a mosquito life-cycle diagram. Before distillation, the student misinterprets the transition relationships and incorrectly selects Digestion. After distillation, the student correctly follows the directional arrows and identifies Oviposition as the preceding stage. This demonstrates improved reasoning over structured visual information and its logical relationships.

As shown in Fig.~\ref{fig-sample}(b), the fine-grained perception task requires recognizing a phone number written on a boat. Before distillation, the student fails to identify the small text and incorrectly rejects all options. After distillation, it accurately reads the phone number and selects the correct answer. Together, these examples illustrate that multi-expert on-policy distillation can transfer complementary domain capabilities into a unified student, improving both visual reasoning and fine-grained perception without requiring privileged visual information at inference.

\section{Conclusion}
CP-MOPD is proposed as a consensus-guided multi-expert on-policy distillation framework for integrating complementary visual capabilities. Our method selects the expert with the strongest expertise alignment at each retained token and filters conflicting supervision through cross-expert teaching consistency. Experiments on 12 benchmarks demonstrate that CP-MOPD improves visual STEM reasoning, fine-grained visual perception, and general visual understanding on both 4B and 8B multimodal large language models. On the 4B model, CP-MOPD achieves relative gains of 18.4\%, 12.4\%, and 8.3\% over the base model in these three categories, respectively. Moreover, performance improves even when approximately 60\% of token-level supervision is masked, highlighting the importance of supervision quality in on-policy distillation.

{
    \small
    \bibliographystyle{ieeenat_fullname}
    \bibliography{reference}

@article{vicur,
  title={Vicur: Visual cues as recoverable privilege for multimodal on-policy distillation},
  author={Tian, Kanghui and Liu, Siyuan and Yan, Ziang and Xia, Sheng and Dong, Shuai and Wang, Yi},
  journal={arXiv preprint arXiv:2606.05718},
  year={2026}
}

@article{vision-opd,
  title={Vision-opd: Learning to see fine details for multimodal llms via on-policy self-distillation},
  author={Yuan, Qianhao and Lou, Jie and Yu, Xing and Lin, Hongyu and Sun, Le and Han, Xianpei and Lu, Yaojie},
  journal={arXiv preprint arXiv:2605.18740},
  year={2026}
}

@misc{VC-OPD,
      title={VC-OPD: Learning to See What Matters via Visual Cue On-Policy Self-Distillation}, 
      author={Qinxuan Wang and Zheyu Zhang and Yijing Yang and Han Shu and Chuang Wang and Peipei Yang and Shuo Tang and Jie Hu and Shiming Xiang},
      year={2026},
      eprint={2611.32292},
      archivePrefix={arXiv},
      primaryClass={cs.AI},
      url={https://arxiv.org/abs/2611.32292}, 
}

@article{Idefics3,
  title={Building and better understanding vision-language models: insights and future directions},
  author={Lauren{\c{c}}on, Hugo and Marafioti, Andr{\'e}s and Sanh, Victor and Tronchon, L{\'e}o},
  journal={arXiv preprint arXiv:2408.12637},
  year={2024}
}

@article{Internvl3.5,
  title={Internvl3.5: Advancing open-source multimodal models in versatility, reasoning, and efficiency},
  author={Wang, Weiyun and Gao, Zhangwei and Gu, Lixin and Pu, Hengjun and Cui, Long and Wei, Xingguang and Liu, Zhaoyang and Jing, Linglin and Ye, Shenglong and Shao, Jie and others},
  journal={arXiv preprint arXiv:2508.18265},
  year={2025}
}

@article{open-mopd,
  title={Open-mopd: Diagnosing and fixing capability imbalance in multi-teacher on-policy distillation},
  author={Gao, Huan-ang and Chi, Haohan and Yan, Yong and Feng, Shiyuan and Wu, Hanlin and Jiang, Zheng and He, Bingxiang and Ma, Wei-Ying and Zhang, Ya-Qin and Zhou, Hao},
  journal={arXiv preprint arXiv:2608.19098},
  year={2026}
}

@article{mopd-router,
  title={MOPD-Router: Rethinking Teacher Routing in Multi-Teacher On-Policy Distillation},
  author={Xu, Tianze and Zheng, Yanzhao and Zhang, Zhentao and Yu, Yuanqiang and Ma, Chao and Zhu, Jihuai and Wu, Lelun and Ye, Lyumanshan and Liu, Pengfei and Dong, Baohua and others},
  journal={arXiv preprint arXiv:2609.30837},
  year={2026}
}

@article{GRPO2024,
  title={Deepseekmath: Pushing the limits of mathematical reasoning in open language models},
  author={Shao, Zhihong and Wang, Peiyi and Zhu, Qihao and Xu, Runxin and Song, Junxiao and Bi, Xiao and Zhang, Haowei and Zhang, Mingchuan and Li, YK and Wu, Yang and others},
  journal={arXiv preprint arXiv:2402.03300},
  year={2024}
}

@article{OPSD2026,
  title={Self-distilled reasoner: On-policy self-distillation for large language models},
  author={Zhao, Siyan and Xie, Zhihui and Liu, Mengchen and Huang, Jing and Pang, Guan and Chen, Feiyu and Grover, Aditya},
  journal={arXiv preprint arXiv:2601.18734},
  year={2026}
}

@article{Qwen3vl2025,
  title={Qwen3-vl technical report},
  author={Bai, Shuai and Cai, Yuxuan and Chen, Ruizhe and Chen, Keqin and Chen, Xionghui and Cheng, Zesen and Deng, Lianghao and Ding, Wei and Gao, Chang and Ge, Chunjiang and others},
  journal={arXiv preprint arXiv:2511.21631},
  year={2025}
}

@article{hinton2015distilling,
  title={Distilling the knowledge in a neural network},
  author={Hinton, Geoffrey and Vinyals, Oriol and Dean, Jeff},
  journal={arXiv preprint arXiv:1503.02531},
  year={2015}
}

@inproceedings{agarwal2024onpolicy,
  title={On-policy distillation of language models: Learning from self-generated mistakes},
  author={Agarwal, Rishabh and Vieillard, Nino and Zhou, Yongchao and Stanczyk, Piotr and Ramos Garea, Sabela and Geist, Matthieu and Bachem, Olivier},
  booktitle={International Conference on Learning Representations},
  volume={2024},
  pages={21246--21263},
  year={2024}
}

@inproceedings{gu2024minillm,
  title={Minillm: Knowledge distillation of large language models},
  author={Gu, Yuxian and Dong, Li and Wei, Furu and Huang, Minlie},
  booktitle={International Conference on Learning Representations},
  volume={2024},
  pages={32694--32717},
  year={2024}
}

@article{rusu2015policy,
  title={Policy distillation},
  author={Rusu, Andrei A and Colmenarejo, Sergio Gomez and Gulcehre, Caglar and Desjardins, Guillaume and Kirkpatrick, James and Pascanu, Razvan and Mnih, Volodymyr and Kavukcuoglu, Koray and Hadsell, Raia},
  journal={arXiv preprint arXiv:1511.06295},
  year={2015}
}

@article{ma2026mopd,
  title={Mopd: Multi-teacher on-policy distillation for capability integration in llm post-training},
  author={Ma, Wenhan and Wei, Jianyu and Zhao, Liang and Zhang, Hailin and Xiao, Bangjun and Li, Lei and Yang, Qibin and Gao, Bofei and Wang, Yudong and Li, Rang and others},
  journal={arXiv preprint arXiv:2606.30406},
  year={2026}
}

@article{ma2026promptsd,
  title={One Student, Many Teachers: Multi-Task On-Policy Distillation via Soft-Prompt Privileged Context},
  author={Ma, Yingzi and Zhu, Zichen and Jiang, Ming and Xiao, Chaowei},
  journal={arXiv preprint arXiv:2607.18293},
  year={2026}
}

@article{he2026learn,
  title={Learn from whoever is right: Answer-verified multi-teacher distillation for multi-domain LLMs},
  author={He, Xixiang and Li, Xingming and Wu, Baiqi and Sun, Qiyao and Ji, Xuanyu and Cheng, Ao and Hu, Qingyong},
  journal={arXiv preprint arXiv:2609.02548},
  year={2026}
}

@article{du2020agree,
  title={Agree to disagree: Adaptive ensemble knowledge distillation in gradient space},
  author={Du, Shangchen and You, Shan and Li, Xiaojie and Wu, Jianlong and Wang, Fei and Qian, Chen and Zhang, Changshui},
  journal={advances in neural information processing systems},
  volume={33},
  pages={12345--12355},
  year={2020}
}

@inproceedings{yuan2021reinforced,
  title={Reinforced multi-teacher selection for knowledge distillation},
  author={Yuan, Fei and Shou, Linjun and Pei, Jian and Lin, Wutao and Gong, Ming and Fu, Yan and Jiang, Daxin},
  booktitle={Proceedings of the AAAI conference on artificial intelligence},
  volume={35},
  number={16},
  pages={14284--14291},
  year={2021}
}

@inproceedings{yang2025mtkdrl,
  title={Multi-teacher knowledge distillation with reinforcement learning for visual recognition},
  author={Yang, Chuanguang and Yu, Xinqiang and Yang, Han and An, Zhulin and Yu, Chengqing and Huang, Libo and Xu, Yongjun},
  booktitle={Proceedings of the AAAI Conference on Artificial Intelligence},
  volume={39},
  number={9},
  pages={9148--9156},
  year={2025}
}

@article{yu2020pcgrad,
  title={Gradient surgery for multi-task learning},
  author={Yu, Tianhe and Kumar, Saurabh and Gupta, Abhishek and Levine, Sergey and Hausman, Karol and Finn, Chelsea},
  journal={Advances in neural information processing systems},
  volume={33},
  pages={5824--5836},
  year={2020}
}

@article{yadav2023ties,
  title={Ties-merging: Resolving interference when merging models},
  author={Yadav, Prateek and Tam, Derek and Choshen, Leshem and Raffel, Colin and Bansal, Mohit},
  journal={Advances in neural information processing systems},
  volume={36},
  pages={7093--7115},
  year={2023}
}

@inproceedings{yin2026hopd,
    title = "{H}-{OPD}: Confidence Aware Heterogeneous Multi-Teacher Multimodal On-Policy Distillation",
    author = "Yin, Qixiang  and
      Yao, Huanjin  and
      Yuchen, Cai  and
      Chen, Jianghao  and
      Wang, Ziyi  and
      Yang, Min  and
      Su, Fei  and
      Zhao, Zhicheng",
    editor = "Lee, Hung-Yi  and
      Dev, Sunipa  and
      Li, Junyi Jessy  and
      Elliott, Desmond",
    booktitle = "Proceedings of the 2026 Conference on Empirical Methods in Natural Language Processing",
    month = oct,
    year = "2026",
    address = "Budapest, Hungary",
    publisher = "Association for Computational Linguistics",
    url = "https://aclanthology.org/2026.emnlp-main.208/",
    doi = "10.18653/2026.emnlp-main.208",
    pages = "4780--4797",
    ISBN = "979-8-89176-459-0"
}

@article{heo2026opd2,
  title={On-Policy Delta Distillation},
  author={Heo, Byeongho and Hwang, Jaehui and Yun, Sangdoo and Han, Dongyoon},
  journal={arXiv preprint arXiv:2607.15161},
  year={2026}
}

@article{sang2026deltamopd,
  title={Composing What Each Teacher Learned: Multi-Teacher On-Policy Distillation through Teacher-Relative Shifts},
  author={Sang, Hejian and Zhou, Zhengze and Hamidi, Shayan Mohajer and Li, Xiaomin and Jain, Rohit and Geramifard, Alborz},
  journal={arXiv preprint arXiv:2610.10460},
  year={2026}
}

@article{yin2026sfmopd,
  title={Slow-Fast Multi-Teacher On-Policy Distillation for Capability Preservation},
  author={Yin, Xiaofei and Chu, Tong and Fu, Jiyuan and Lan, Jun and Zhou, Shuheng and Zhu, Huijia},
  journal={arXiv preprint arXiv:2610.02324},
  year={2026}
}

@inproceedings{wang2025vlrethinker,
 author = {Wang, Haozhe and Qu, Chao and Huang, Zuming and Chu, Wei and Lin, Fangzhen and Chen, Wenhu},
 booktitle = {Advances in Neural Information Processing Systems},
 doi = {10.52202/085713-1037},
 editor = {D. Belgrave and C. Zhang and H. Lin and R. Pascanu and P. Koniusz and M. Ghassemi and N. Chen},
 pages = {30865--30891},
 publisher = {Curran Associates, Inc.},
 title = {VL-Rethinker: Incentivizing Self-Reflection of Vision-Language Models with Reinforcement Learning},
 url = {https://proceedings.neurips.cc/paper_files/paper/2025/file/2c84844a559e4f962752570bff456ae4-Paper-Conference.pdf},
 volume = {38, Main Conference},
 year = {2025}
}

@inproceedings{lu2024mathvista,
  title={Mathvista: Evaluating mathematical reasoning of foundation models in visual contexts},
  author={Lu, Pan and Bansal, Hritik and Xia, Tony and Liu, Jiacheng and Li, Chunyuan and Hajishirzi, Hannaneh and Cheng, Hao and Chang, Kai-Wei and Galley, Michel and Gao, Jianfeng},
  booktitle={International Conference on Learning Representations},
  volume={2024},
  pages={23439--23554},
  year={2024}
}

@article{wang2024mathvision,
  title={Measuring multimodal mathematical reasoning with math-vision dataset},
  author={Wang, Ke and Pan, Junting and Shi, Weikang and Lu, Zimu and Ren, Houxing and Zhou, Aojun and Zhan, Mingjie and Li, Hongsheng},
  journal={Advances in Neural Information Processing Systems},
  volume={37},
  pages={95095--95169},
  year={2024}
}

@inproceedings{zhang2024mathverse,
  title={Mathverse: Does your multi-modal llm truly see the diagrams in visual math problems?},
  author={Zhang, Renrui and Jiang, Dongzhi and Zhang, Yichi and Lin, Haokun and Guo, Ziyu and Qiu, Pengshuo and Zhou, Aojun and Lu, Pan and Chang, Kai-Wei and Qiao, Yu and others},
  booktitle={European Conference on Computer Vision},
  pages={169--186},
  year={2024},
  organization={Springer}
}

@inproceedings{qiao2025wemath,
    title = "We-Math: Does Your Large Multimodal Model Achieve Human-like Mathematical Reasoning?",
    author = "Qiao, Runqi  and
      Tan, Qiuna  and
      Dong, Guanting  and
      Wu, Minhui  and
      Sun, Chong  and
      Song, Xiaoshuai  and
      Wang, Jiapeng  and
      GongQue, Zhuoma  and
      Lei, Shanglin  and
      Zhang, YiFan  and
      Wei, Zhe  and
      Zhang, Miaoxuan  and
      Qiao, Runfeng  and
      Zong, Xiao  and
      Xu, Yida  and
      Yang, Peiqing  and
      Bao, Zhimin  and
      Diao, Muxi  and
      Li, Chen  and
      Zhang, Honggang",
    editor = "Che, Wanxiang  and
      Nabende, Joyce  and
      Shutova, Ekaterina  and
      Pilehvar, Mohammad Taher",
    booktitle = "Proceedings of the 63rd Annual Meeting of the {A}ssociation for {C}omputational {L}inguistics (Volume 1: Long Papers)",
    month = jul,
    year = "2025",
    address = "Vienna, Austria",
    publisher = "Association for Computational Linguistics",
    url = "https://aclanthology.org/2025.acl-long.983/",
    doi = "10.18653/v1/2025.acl-long.983",
    pages = "20023--20070",
    ISBN = "979-8-89176-251-0"
}

@inproceedings{zou2025dynamath,
  title={Dynamath: A dynamic visual benchmark for evaluating mathematical reasoning robustness of vision language models},
  author={Zou, Chengke and Guo, Xingang and Yang, Rui and Zhang, Junyu and Hu, Bin and Zhang, Huan},
  booktitle={International Conference on Learning Representations},
  volume={2025},
  pages={48337--48383},
  year={2025}
}

@inproceedings{wu2024vstar,
  title={V*: Guided visual search as a core mechanism in multimodal llms},
  author={Wu, Penghao and Xie, Saining},
  booktitle={2024 IEEE/CVF Conference on Computer Vision and Pattern Recognition (CVPR)},
  pages={13084--13094},
  year={2024},
  organization={IEEE}
}

@article{wei2026zoombench,
  title={Zooming without Zooming: Region-to-Image Distillation for Fine-Grained Multimodal Perception},
  author={Wei, Lai and He, Liangbo and Lan, Jun and Dong, Lingzhong and Cai, Yutong and Li, Siyuan and Zhu, Huijia and Wang, Weiqiang and Kong, Linghe and Wang, Yue and others},
  journal={arXiv preprint arXiv:2602.11858},
  year={2026}
}

@inproceedings{wang2025hrbench,
  title={Divide, conquer and combine: A training-free framework for high-resolution image perception in multimodal large language models},
  author={Wang, Wenbin and Ding, Liang and Zeng, Minyan and Zhou, Xiabin and Shen, Li and Luo, Yong and Yu, Wei and Tao, Dacheng},
  booktitle={Proceedings of the AAAI Conference on Artificial Intelligence},
  volume={39},
  number={8},
  pages={7907--7915},
  year={2025}
}

@inproceedings{yue2025mmmupro,
  title={Mmmu-pro: A more robust multi-discipline multimodal understanding benchmark},
  author={Yue, Xiang and Zheng, Tianyu and Ni, Yuansheng and Wang, Yubo and Zhang, Kai and Tong, Shengbang and Sun, Yuxuan and Yu, Botao and Zhang, Ge and Sun, Huan and others},
  booktitle={Proceedings of the 63rd Annual Meeting of the Association for Computational Linguistics (Volume 1: Long Papers)},
  pages={15134--15186},
  year={2025}
}

@inproceedings{kembhavi2016ai2d,
  title={A diagram is worth a dozen images},
  author={Kembhavi, Aniruddha and Salvato, Mike and Kolve, Eric and Seo, Minjoon and Hajishirzi, Hannaneh and Farhadi, Ali},
  booktitle={European conference on computer vision},
  pages={235--251},
  year={2016},
  organization={Springer}
}

@article{tong2024cambrian,
  title={Cambrian-1: A fully open, vision-centric exploration of multimodal llms},
  author={Tong, Shengbang and Brown, Ellis and Wu, Penghao and Woo, Sanghyun and Middepogu, Manoj and Akula, Sai C and Yang, Jihan and Yang, Shusheng and Iyer, Adithya and Pan, Xichen and others},
  journal={Advances in Neural Information Processing Systems},
  volume={37},
  pages={87310--87356},
  year={2024}
}

@article{chen2024we,
  title={Are we on the right way for evaluating large vision-language models?},
  author={Chen, Lin and Li, Jinsong and Dong, Xiaoyi and Zhang, Pan and Zang, Yuhang and Chen, Zehui and Duan, Haodong and Wang, Jiaqi and Qiao, Yu and Lin, Dahua and others},
  journal={Advances in Neural Information Processing Systems},
  volume={37},
  pages={27056--27087},
  year={2024}
}

@inproceedings{zhang2025r1vl,
  title={R1-vl: Learning to reason with multimodal large language models via step-wise group relative policy optimization},
  author={Zhang, Jingyi and Huang, Jiaxing and Yao, Huanjin and Liu, Shunyu and Zhang, Xikun and Lu, Shijian and Tao, Dacheng},
  booktitle={2025 IEEE/CVF International Conference on Computer Vision (ICCV)},
  pages={1859--1869},
  year={2025},
  organization={IEEE}
}

@inproceedings{liu2025visualrft,
  title={Visual-rft: Visual reinforcement fine-tuning},
  author={Liu, Ziyu and Sun, Zeyi and Zang, Yuhang and Dong, Xiaoyi and Cao, Yuhang and Duan, Haodong and Lin, Dahua and Wang, Jiaqi},
  booktitle={2025 IEEE/CVF International Conference on Computer Vision (ICCV)},
  pages={2034--2044},
  year={2025},
  organization={IEEE}
}

@article{schmitt2018kickstarting,
  title={Kickstarting deep reinforcement learning},
  author={Schmitt, Simon and Hudson, Jonathan J and Zidek, Augustin and Osindero, Simon and Doersch, Carl and Czarnecki, Wojciech M and Leibo, Joel Z and Kuttler, Heinrich and Zisserman, Andrew and Simonyan, Karen and others},
  journal={arXiv preprint arXiv:1803.03835},
  year={2018}
}
}

\clearpage
\setcounter{page}{1}
\maketitlesupplementary

\section{Datasets}
\label{sec:appendix_datasets}

\subsection{Training Datasets}

The Visual STEM and Visual Detail training datasets target complementary domain-specific visual capabilities. Each dataset contains approximately 6,000 samples for independently training the corresponding domain expert through Group Relative Policy Optimization (GRPO). For subsequent multi-expert on-policy distillation, we combine the datasets to transfer the experts' complementary knowledge to a single student model. During this stage, the teachers receive domain-specific visual privileged information recoverable from the original images.

\paragraph{Visual STEM Dataset.}
The Visual STEM training set comprises approximately 6,000 samples drawn at random from ViRL39K. Introduced by VL-Rethinker~\cite{wang2025vlrethinker}, ViRL39K contains 38,870 visual question-answer pairs with verifiable answers, covering mathematical and scientific reasoning problems involving charts, diagrams, tables, documents, and spatial relationships. These tasks require models to interpret visual evidence and reason systematically, making them suitable for training the Visual STEM expert $\mathcal{M}_{vs}$ through reinforcement learning. During on-policy distillation, each selected sample is paired with a question-conditioned Visual Cue that serves as privileged information for the teachers. These textual cues explicitly describe task-relevant visual evidence without revealing the answer.

\paragraph{Visual Detail Dataset.}
The training data for the Visual Detail expert $\mathcal{M}_{vd}$ come from the approximately 6,000-sample fine-grained visual question-answering dataset released with Vision-OPD~\cite{vision-opd}. Its focus on small objects and local details in natural images supports the development of small-object recognition and fine-grained visual perception. Each sample is associated with a specific image region. Cropping and enlarging this region produces the Visual Pixel privileged information used during on-policy distillation, giving the teachers a clearer view of the relevant details.

\subsection{Evaluation Datasets}

The evaluation covers 12 benchmarks in three categories: Visual STEM Reasoning, Visual Fine-grained Perception, and General Visual Retention. The first two assess mathematical and scientific reasoning from visual inputs and the perception of local visual details, respectively. The third examines how well the student retains its general multimodal understanding after distillation. For each category, we report the arithmetic mean of its constituent benchmark scores.

\paragraph{Visual STEM Reasoning.}
Five benchmarks assess visual STEM reasoning. \texttt{MathVista\_MINI}~\cite{lu2024mathvista} evaluates mathematical reasoning grounded in visual information such as geometric figures, charts, and diagrams. \texttt{MathVision\_MINI}~\cite{wang2024mathvision} focuses on challenging visual problems that require advanced mathematical reasoning. By varying the combination of visual and textual information, \texttt{MathVerse\_MINI}~\cite{zhang2024mathverse} examines how well a model integrates multimodal evidence to solve mathematical problems. \texttt{WeMath}~\cite{qiao2025wemath} assesses reasoning across a hierarchy of mathematical concepts, while \texttt{DynaMath}~\cite{zou2025dynamath} tests robustness and generalization by dynamically varying the conditions of visual mathematics problems.

\paragraph{Visual Fine-grained Perception.}
Three benchmarks assess fine-grained visual perception. \texttt{VStarBench}~\cite{wu2024vstar} tests the ability to recognize and localize small objects in complex scenes, with an emphasis on easily overlooked details. For ZoomBench, we use its multiple-choice subset, \texttt{ZoomBench\_MCQ}~\cite{wei2026zoombench}, to evaluate fine-grained understanding of local image regions. \texttt{HRBench4K}~\cite{wang2025hrbench} uses the 4K setting of HR-Bench to assess perception and understanding in high-resolution images, where small objects and subtle visual attributes are particularly important. Together, these benchmarks measure the ability to identify and interpret fine-grained visual evidence and use it in reasoning.

\paragraph{General Visual Retention.}
Four benchmarks assess how well the student retains general multimodal understanding after integrating domain-specific expertise. \texttt{MMMU\_Pro\_V}~\cite{yue2025mmmupro} uses the vision-only setting of MMMU-Pro, in which both questions and answer choices are presented as images, to test multidisciplinary knowledge and multimodal reasoning. \texttt{AI2D\_TEST}~\cite{kembhavi2016ai2d} examines the ability to interpret scientific diagrams and answer questions using the information they contain. \texttt{CV-Bench-2D}~\cite{tong2024cambrian} focuses on fundamental aspects of two-dimensional perception, including object counting and spatial relationships. \texttt{MMStar}~\cite{chen2024we} evaluates broader multimodal understanding and reasoning across diverse visual tasks.

\section{Hyperparameter Settings}
We employ GRPO to train domain experts from the base model and subsequently integrate their knowledge into a unified student model through distillation. During distillation, all teacher models and the shared base model remain frozen, while only the student parameters are updated. The optimizer configuration, learning rate schedule, sequence lengths, and evaluation-related hyperparameters are detailed in Table~\ref{tab-hyperparameters}.

All results in Table~\ref{tab-main_results} are obtained under a unified evaluation protocol. The Open-Weight Model Baselines are evaluated directly using their publicly available model weights without additional training. For post-training methods, Open-MOPD and MOPD-Router are trained on the same training datasets as our method using their official implementations and default configurations. OPSD uses the same training datasets and hyperparameter settings as our method, with Visual Cue and Visual Pixel serving as privileged information for their respective domains. Vision-OPD is trained using its official implementation and original training dataset. All methods are evaluated under the same protocol to ensure comparability.

\begin{table}[t]
\centering
\caption{Hyperparameter settings for CP-MOPD training.}
\small
\renewcommand{\arraystretch}{1.05}
\begin{tabular}{lll}
\toprule
\textbf{Category} & \textbf{Hyperparameter} & \textbf{Value} \\
\midrule
Data & Train batch size & 96 \\
Data & Actor mini-batch size & 96 \\
Data & Samples per prompt & 8 \\
Data & Max prompt length & 8192 \\
Data & Max response length & 4096 \\
Data & Total training steps & 60 \\
\midrule
GRPO & PPO epochs & 1 \\
GRPO & Clip ratio (low/high) & 0.2 / 0.3 \\
GRPO & Advantage normalization & Enabled \\
GRPO & Rollout temperature & 1.0 \\
GRPO & Reward & $0.9C + 0.1F$ \\
\midrule
Distillation & Distillation top-$k$ & 100 \\
Distillation & Distillation top-$k$ source & student model \\
Distillation & JSD mixing coefficient ($\lambda$) & 0.5 \\
Distillation & Teacher model update & Frozen \\
Distillation & Reward model & Disabled \\
Distillation & Tail probability bucket & Enabled \\
\midrule
Optimization & Learning rate & $2\times10^{-6}$ \\
Optimization & LR scheduler type & constant \\
Optimization & Weight decay & 0.01 \\
Optimization & LR warmup steps & 10 \\
Optimization & Optimizer & AdamW \\
\midrule
Consensus Policy & Consensus threshold & 0 \\
Consensus Policy & Policy direction top-$k$ & 16 \\
\midrule
Evaluation & Evaluation Tool & VLMEvalKit \\
Evaluation & Inference engine & vLLM \\
Evaluation & Model class & LMDeployAPI \\
Evaluation & Max generation tokens & 4096 \\
Evaluation & Judge model & Qwen3.5-27B \\
Evaluation & Sampling temperature & 0.0 \\
\bottomrule
\end{tabular}
\vspace{2pt}
\parbox{\columnwidth}{\footnotesize
\textit{Note.}
For the GRPO reward, $C,F\in\{0,1\}$.
$C$ indicates answer correctness, while $F$ indicates whether
the response follows the prompt requirement to enclose
the final answer in \texttt{\textbackslash boxed\{\}}. The Data and Optimization hyperparameters are shared by both GRPO expert training and CP-MOPD student distillation.
}
\label{tab-hyperparameters}
\end{table}

\section{Results of Ablation Experiments for CP-MOPD}

Table~\ref{tab-ablation2} presents the complete ablation results of CP-MOPD across different model scales, further validating the effectiveness of its individual components.

{Domain Experts and Visual Privileged Information.}
Independently trained domain experts exhibit distinct capability strengths, while simply mixing data from different domains or visual privileged information does not consistently yield balanced performance gains. Combining domain expert training with OPSD further improves performance on the corresponding visual tasks, indicating that domain expertise and recoverable visual privileged information are complementary.

{Dynamic Teacher Selection and Token Masking.}
Introducing dynamic teacher selection or token masking alone improves performance on some tasks. When both mechanisms are combined, CP-MOPD achieves the highest average performance across all three evaluation categories at different model scales, demonstrating that dynamic teacher selection and selective supervision complement each other and facilitate more balanced cross-domain knowledge integration.

{Effectiveness of Consensus Constraints.}
Removing either the expertise alignment constraint $\alpha$ or the cross-expert teaching consistency constraint $\beta$ reduces the average performance across all three evaluation categories at different model scales. This indicates that the two constraints are complementary, jointly filtering unreliable or conflicting supervision signals and thereby improving the effectiveness of multi-expert distillation.

\begin{table*}[t]
\centering
\setlength{\tabcolsep}{2pt}
\renewcommand{\arraystretch}{1.15}
\caption{The ablation experiment results of CP-MOPD. The subscript ``$_{\mathrm{m}}$'' denotes the MINI version. Within each model scale, the best and second-best results across all rows, including the two ``Ours without'' variants, are highlighted in bold and underlined, respectively. Ties receive the same highlighting.}
\resizebox{\textwidth}{!}{\begin{tabular}{l|cccccc|cccc|ccccc}
\toprule
& \multicolumn{6}{c|}{Visual STEM Reasoning} & \multicolumn{4}{c|}{Visual Fine-grained Perception} & \multicolumn{5}{c}{General Visual Retention} \\
\midrule
Model & MathVista$_{\mathrm{m}}$ & MathVision$_{\mathrm{m}}$ & MathVerse$_{\mathrm{m}}$ & WeMath & DynaMath & \textbf{Avg.} & VStarB & ZoomB-MCQ & HRB-4K & \textbf{Avg.} & MMMU$_{\mathrm{Pro}}^{\mathrm{V}}$ & AI2D$_{\mathrm{Test}}$ & CVB-2D & MMStar & \textbf{Avg.} \\
\midrule

\multicolumn{16}{c}{Base Model: Qwen3-VL-4B-Instruct} \\
\midrule
Qwen3-VL-4B (base) & 73.00 & 40.79 & 31.09 & 47.90 & 64.83 & 51.52 & 67.02 & 41.45 & 61.37 & 56.61 & 29.31 & 83.84 & 77.80 & 67.53 & 64.62 \\
GRPO (teacher$_{\mathrm{vs}}$) & 75.50 & 42.43 & 32.49 & 49.71 & 64.29 & 52.88 & 66.49 & 41.61 & 65.00 & 57.70 & 31.62 & \underline{85.04} & 77.89 & \textbf{71.53} & 66.52 \\
GRPO (teacher$_{\mathrm{vd}}$) & 76.00 & 43.42 & 32.23 & 54.48 & 66.39 & 54.50 & 73.82 & 44.52 & 68.75 & 62.36 & 29.94 & 84.42 & 78.96 & 69.27 & 65.65 \\
GRPO (mix) & 72.60 & 42.76 & 31.47 & 50.00 & 64.73 & 52.31 & 68.06 & 42.74 & 65.62 & 58.81 & 30.00 & 84.81 & 79.02 & 69.87 & 65.93 \\
\midrule

OPSD (visual cue) & 75.50 & 40.46 & 52.41 & 46.48 & 64.33 & 55.84 & 68.59 & 37.90 & 64.88 & 57.12 & 41.50 & 83.26 & 79.03 & 67.53 & 67.83 \\
OPSD (visual pixel) & 75.10 & 40.13 & 52.54 & 45.05 & 63.73 & 55.31 & 75.39 & 42.58 & 66.50 & 61.49 & 40.35 & 82.77 & 77.05 & 66.33 & 66.63 \\
OPSD (mix) & 75.50 & 38.49 & 51.52 & 45.14 & 64.51 & 55.03 & \textbf{76.96} & 41.13 & 65.75 & 61.28 & 40.87 & 82.90 & 78.90 & 68.67 & 67.84 \\

GRPO+OPSD (visual cue) & 76.20 & 40.79 & \textbf{57.61} & 52.19 & 65.19 & 58.40 & 73.30 & 38.06 & 64.75 & 58.70 & 41.33 & 84.36 & 78.62 & 69.73 & 68.51 \\
GRPO+OPSD (visual pixel) & 75.40 & 41.12 & 54.82 & 52.57 & 65.75 & 57.93 & \underline{75.92} & \textbf{45.81} & 69.12 & \textbf{63.62} & 42.83 & 83.68 & 78.40 & 68.00 & 68.23 \\
\midrule

MOPD & 74.80 & 44.74 & 55.33 & 52.38 & 65.47 & 58.54 & 74.39 & 44.45 & 69.62 & 62.82 & 43.12 & 84.65 & 77.72 & 68.27 & 68.44 \\
+teacher select & 75.80 & 41.78 & 55.46 & \textbf{57.81} & 67.82 & 59.73 & 74.35 & 44.35 & 69.38 & 62.69 & \underline{44.74} & \underline{85.04} & 79.38 & 69.33 & 69.62 \\
+token mask & \textbf{78.30} & \textbf{45.39} & \underline{57.36} & 53.81 & 67.31 & \underline{60.43} & 74.87 & \underline{45.32} & \underline{69.87} & \underline{63.35} & 44.10 & \textbf{85.46} & \textbf{80.20} & 69.27 & 69.76 \\
\textbf{+teacher select+token mask (Ours)} & \underline{77.90} & \underline{45.07} & 56.22 & \textbf{57.81} & \underline{68.08} & \textbf{61.02} & \underline{75.92} & 44.19 & \textbf{70.75} & \textbf{63.62} & \textbf{44.91} & 84.94 & \underline{79.91} & \underline{70.13} & \textbf{69.97} \\
\midrule
Ours without $\beta$ & 75.80 & 44.08 & 57.23 & \underline{55.52} & \textbf{68.24} & 60.18 & 75.44 & 43.87 & 69.25 & 62.85 & \textbf{44.91} & \underline{85.04} & 79.51 & 69.93 & \underline{69.85} \\
Ours without $\alpha$ & 77.60 & 41.12 & 56.22 & \underline{55.52} & 67.11 & 59.51 & 75.39 & 44.03 & 69.75 & 63.06 & 44.39 & 84.59 & 79.21 & 69.00 & 69.30 \\
\midrule
\multicolumn{16}{c}{Base Model: Qwen3-VL-8B-Instruct} \\
\midrule
Qwen3-VL-8B (base) & 77.20 & 45.39 & 36.68 & 53.71 & 67.25 & 56.05 & 71.73 & 43.39 & 65.75 & 60.29 & 40.17 & 84.91 & 78.24 & 70.67 & 68.50 \\
GRPO (teacher$_{\mathrm{vs}}$) & 76.40 & 45.07 & 35.79 & 56.57 & 66.73 & 56.11 & 71.72 & 43.55 & 66.38 & 60.55 & 36.82 & 85.27 & 80.19 & 70.60 & 68.22 \\
GRPO (teacher$_{\mathrm{vd}}$) & 74.60 & \textbf{48.36} & 35.53 & 56.10 & 67.66 & 56.45 & 71.74 & 43.71 & 67.88 & 61.11 & 35.43 & 85.62 & 80.07 & 69.33 & 67.61 \\
GRPO (mix) & 77.50 & 44.41 & 37.82 & \underline{61.43} & 66.75 & 57.58 & 71.73 & \textbf{46.70} & 70.00 & 62.81 & 35.84 & 85.30 & 79.45 & 71.27 & 67.97 \\
\midrule

OPSD (visual cue) & 77.30 & 40.79 & 57.49 & 53.62 & 67.84 & 59.41 & 73.82 & 41.61 & 68.38 & 61.27 & 48.55 & 83.94 & 80.14 & 69.27 & 70.48 \\
OPSD (visual pixel) & 76.50 & 44.41 & 56.60 & 53.71 & 67.37 & 59.72 & 76.96 & 39.84 & 68.00 & 61.60 & 48.79 & 85.14 & 79.67 & 72.53 & 71.53 \\
OPSD (mix) & 77.40 & \textbf{48.36} & 55.84 & 54.10 & 68.30 & 60.80 & 76.96 & 40.65 & 70.12 & 62.58 & 48.44 & 84.29 & 80.22 & 70.13 & 70.77 \\

GRPO+OPSD (visual cue) & 76.90 & 45.07 & 62.06 & 55.52 & 69.38 & 61.79 & 74.87 & 38.06 & 69.25 & 60.73 & 48.21 & 85.72 & 79.70 & \underline{72.67} & 71.58 \\
GRPO+OPSD (visual pixel) & 76.70 & 43.09 & 54.19 & 55.71 & 68.68 & 59.67 & 76.96 & 42.74 & 69.50 & 63.07 & \underline{49.88} & 84.23 & 80.29 & 70.60 & 71.25 \\
\midrule

MOPD & 76.70 & 44.41 & 59.39 & 58.00 & \underline{69.64} & 61.63 & \underline{77.48} & 41.13 & 70.12 & 62.91 & 47.80 & \textbf{86.46} & 80.17 & 71.40 & 71.46 \\
+teacher select & 76.50 & 42.43 & \underline{62.31} & 55.33 & 68.76 & 61.07 & 73.30 & \underline{44.84} & \underline{70.62} & 62.92 & 49.83 & 85.69 & 80.96 & 72.07 & \underline{72.14} \\
+token mask & \underline{78.30} & \underline{47.70} & 60.53 & 58.95 & 69.38 & \underline{62.97} & \underline{77.48} & 42.74 & \textbf{71.50} & \underline{63.91} & 49.60 & 85.59 & 81.24 & 71.27 & 71.93 \\
\textbf{+teacher select+token mask (Ours)} & \textbf{78.50} & 47.04 & \textbf{63.20} & \textbf{61.71} & \textbf{69.72} & \textbf{64.03} & \textbf{77.49} & 44.52 & 70.60 & \textbf{64.20} & \textbf{50.29} & \underline{86.17} & \textbf{81.69} & \textbf{73.67} & \textbf{72.96} \\
\midrule
Ours without $\beta$ & 76.60 & 43.75 & 61.68 & 59.43 & 68.96 & 62.08 & 73.82 & 43.71 & 68.00 & 61.84 & 49.54 & 85.88 & \underline{81.51} & 71.53 & 72.12 \\
Ours without $\alpha$ & 77.40 & 47.04 & 60.66 & 58.00 & 68.62 & 62.34 & 74.87 & 43.55 & 70.37 & 62.93 & 49.77 & 85.85 & 80.85 & 71.80 & 72.07 \\
\bottomrule
\end{tabular}}
\label{tab-ablation2}
\end{table*}

\section{Complementarity of Visual Experts}
\label{sec:expert_complementarity}

\begin{figure}[h]
\centering
\includegraphics[width=\linewidth]{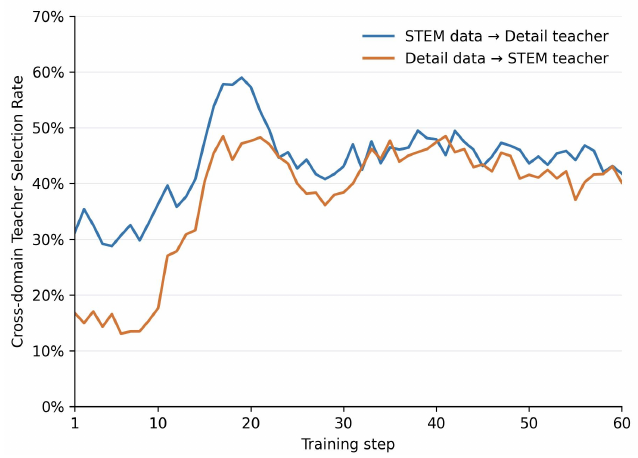}
\caption{Cross-domain teacher selection rates among retained tokens during distillation. The blue curve represents the proportion of tokens assigned to the Detail expert on STEM data, while the orange curve represents the proportion assigned to the STEM expert on Detail data.}
\label{fig-cross-teacher}
\end{figure}

Although the two visual experts are trained on data from different domains, their supervisory roles are not confined to their respective domains. As shown in Fig.~\ref{fig-cross-teacher}, we track the cross-domain teacher selection rates among retained tokens during distillation. As training progresses, both rates gradually increase and stabilize at approximately 40\%--50\% in later stages. These results indicate that the experts' supervisory advantages are not strictly limited by the sample domains, but instead exhibit overlap and complementarity at the token level, supporting the need for dynamic teacher selection.

The Visual STEM teacher focuses on interpreting the overall structure of an image and reasoning about relationships among its elements. The Visual Detail teacher focuses on identifying small objects, local attributes, and subtle visual differences. Their capabilities overlap. As shown in Table~\ref{tab-main_results}, at both the 4B and 8B scales, the Visual Detail teacher outperforms its base model on average in visual STEM reasoning, and the Visual STEM teacher outperforms its base model on average in fine-grained perception. A direct comparison also reveals complementary strengths. The Visual Detail teacher achieves higher average scores in visual STEM reasoning and fine-grained perception, while the Visual STEM teacher achieves a higher average score in general visual understanding and outperforms the Visual Detail teacher on both MMMU-Pro and MMStar at both scales.

A single visual STEM problem often requires both recognizing local details and understanding how they relate to the overall figure. Figure~\ref{fig-sample-stem} illustrates this interplay. After distillation, the student recognizes that the labeled segment extends from the center of the circular base to its circumference. It therefore identifies \(10\,\mathrm{cm}\) as the base radius and uses it to calculate the sector area. In the money demand example, the student correctly identifies \(M\) on the horizontal axis and \(P\) on the vertical axis, then derives the slope \(1/(kY)\) from \(M=kPY\).

Because different reasoning steps within a single problem may draw on different visual capabilities, CP-MOPD selects, at each token position, the teacher whose expertise direction aligns most closely with its teaching direction. It retains supervision only when this alignment is positive and the two teachers' teaching directions also align positively. After joint distillation, both the 4B and 8B students achieve higher average scores than either of their respective teachers in all three evaluation categories. These results support the use of joint distillation to integrate the teachers' complementary strengths into a single student.

\section{Visual Cue Prompt}
\label{sec:visual_cue_prompt}

To construct task-relevant visual privileged information for the Visual STEM domain, we employ an advanced vision-language model $\mathcal{M}_{adv}$ to generate question-conditioned visual cues from the original images. As described in Sec.~\ref{sec:privileged}, the objective is to explicitly identify visual evidence that is useful for answering a given question, without providing additional reasoning or revealing the answer. The complete prompt template is presented in Table~\ref{tab:visual_cue_prompt}.

\begin{table}[t]
\centering
\caption{Prompt template for Visual Cue generation. The image and question placeholders are replaced with the corresponding sample inputs.}
\label{tab:visual_cue_prompt}
\small
\renewcommand{\arraystretch}{1.15}
\begin{tabular}{@{}p{\linewidth}@{}}
\toprule
\textbf{Visual Cue Generation Prompt} \\
\midrule
You are given one image and a visual question. \par\medskip
Describe only the visual facts that are directly useful for answering the question. \par\medskip
Be objective and concise. Do not reason, solve the problem, mention any answer choice, or reveal the final answer. Return only the description. \par\medskip
\textbf{Image:} \par
\texttt{\textless image\textgreater} \par\medskip
\textbf{Question:} \par
\texttt{\{question\}} \\
\bottomrule
\end{tabular}
\end{table}

For each Visual STEM sample, the original image $I$ is provided through the model's visual input, while the question placeholder is replaced with the corresponding question $q$. The model is instructed to describe only the visual information relevant to the question, such as object attributes, spatial relationships, and structural elements in diagrams or charts. Importantly, the prompt explicitly prohibits reasoning steps, references to answer choices, and disclosure of the final answer, ensuring that the generated cues focus on visual evidence rather than solution content.

The resulting textual cue $z_{\mathrm{cue}}$ serves as recoverable visual privileged information during multi-expert on-policy distillation. It provides the teachers with an explicit representation of task-relevant evidence already present in the original image, while the student observes only the original image and question. Consequently, the student can benefit from cue-enhanced teacher supervision without requiring additional privileged information at inference time.
\section{Performance improvement visualization display}

\begin{figure*}[t]
\centering
\includegraphics[width=\linewidth]{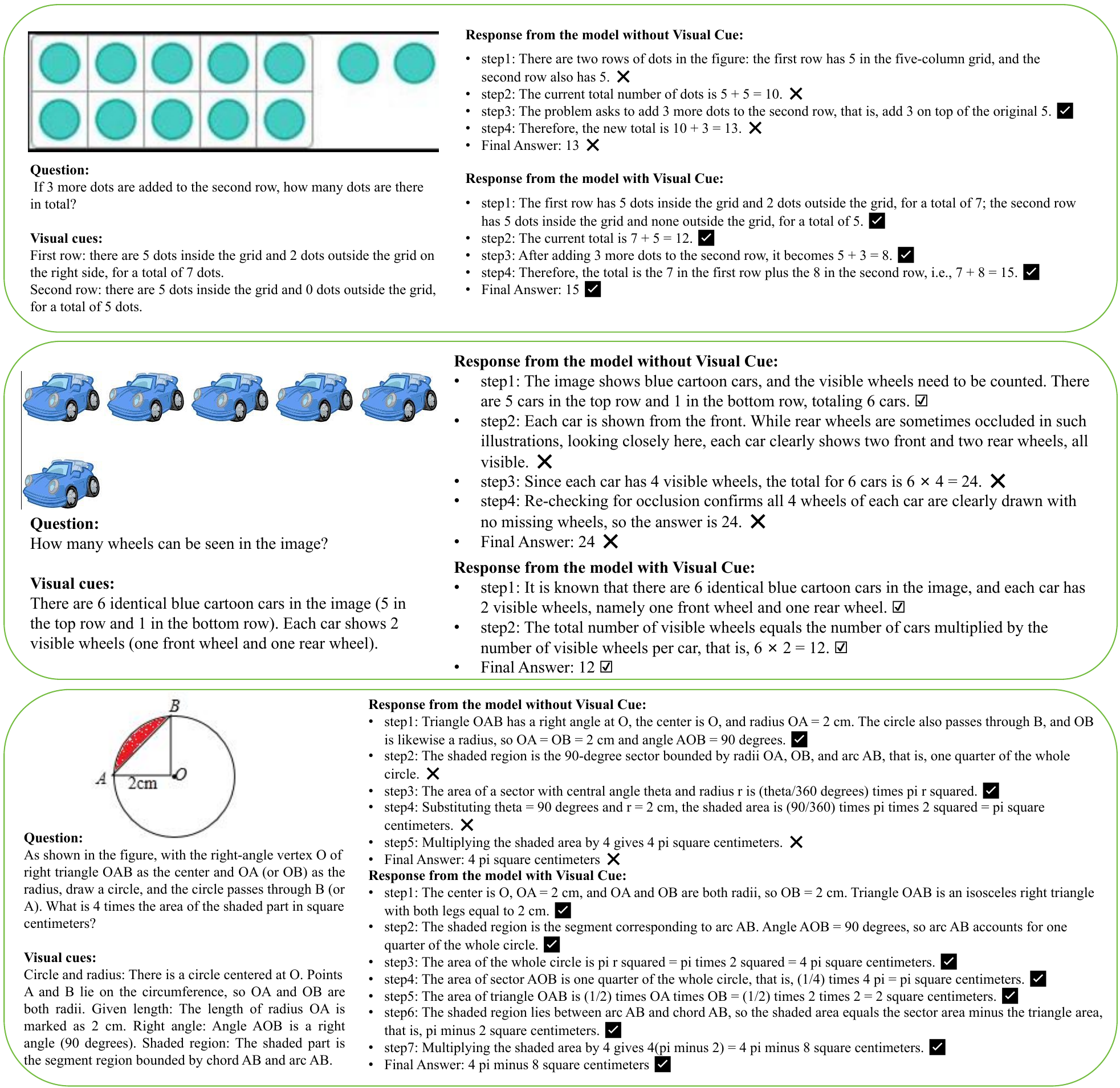}
\caption{Model responses with and without Visual Cue.} 
\label{fig-sample-vc}
\end{figure*}

\begin{figure*}[t]
\centering
\includegraphics[width=\linewidth]{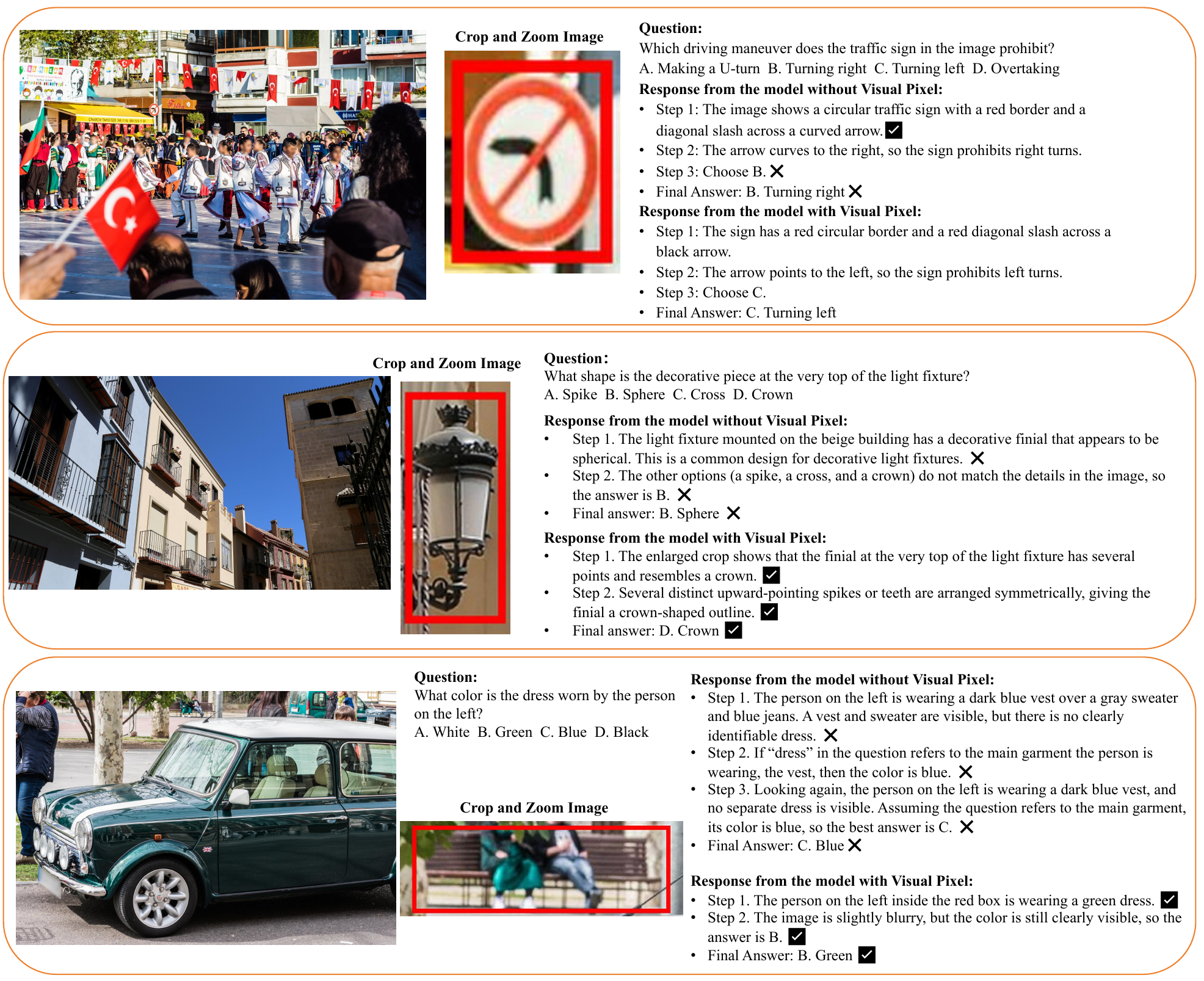}
\caption{Model responses with and without Visual Pixel. Enlarged crops highlight details of the traffic sign, the lamp ornament, and the person's clothing.}
\label{fig-sample-vp}
\end{figure*}

\begin{figure*}[t]
\centering
\includegraphics[width=\linewidth]{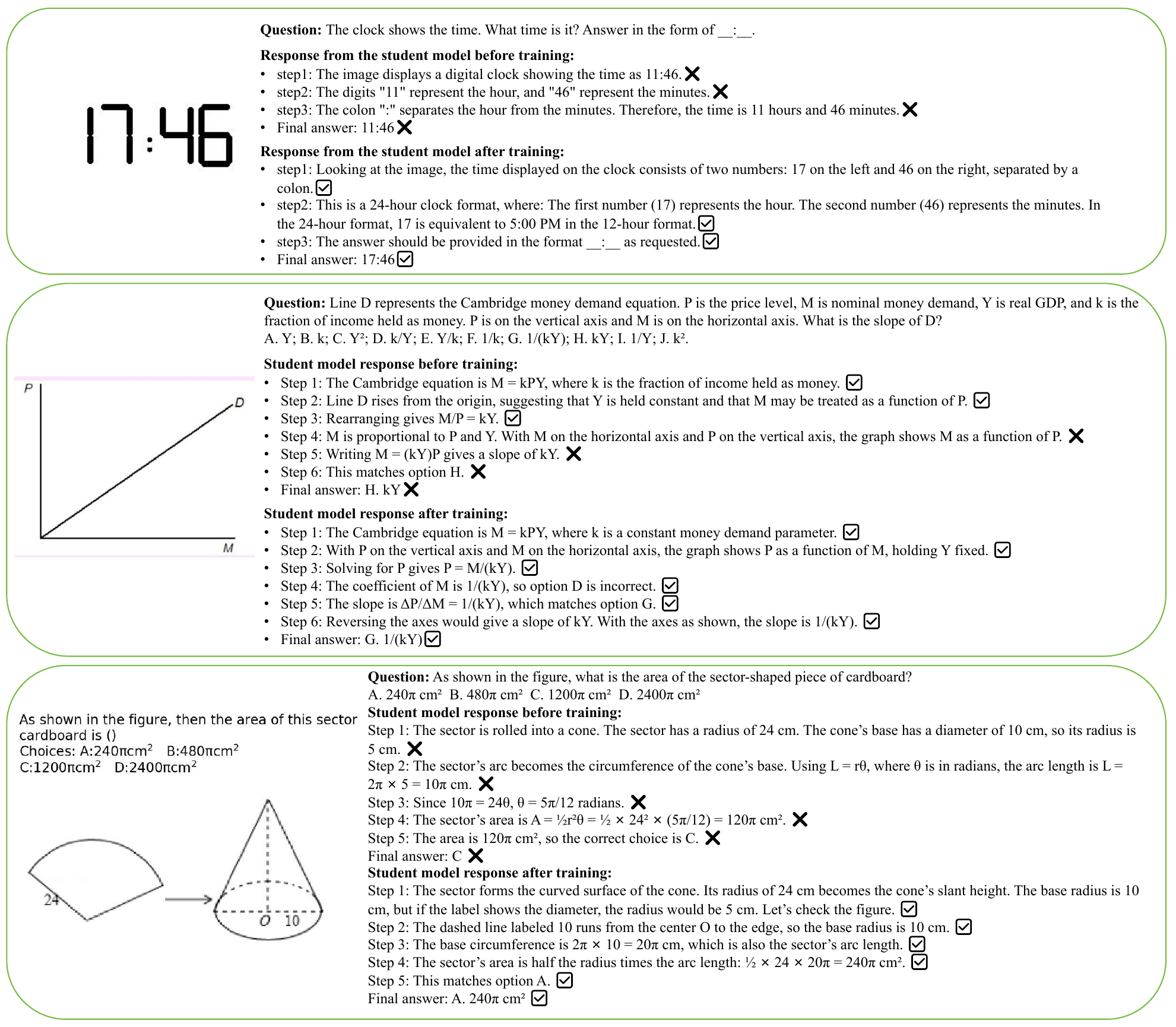}
\caption{Student model responses to visual STEM questions before and after CP-MOPD.}
\label{fig-sample-stem}
\end{figure*}

\begin{figure*}[t]
\centering
\includegraphics[width=\linewidth]{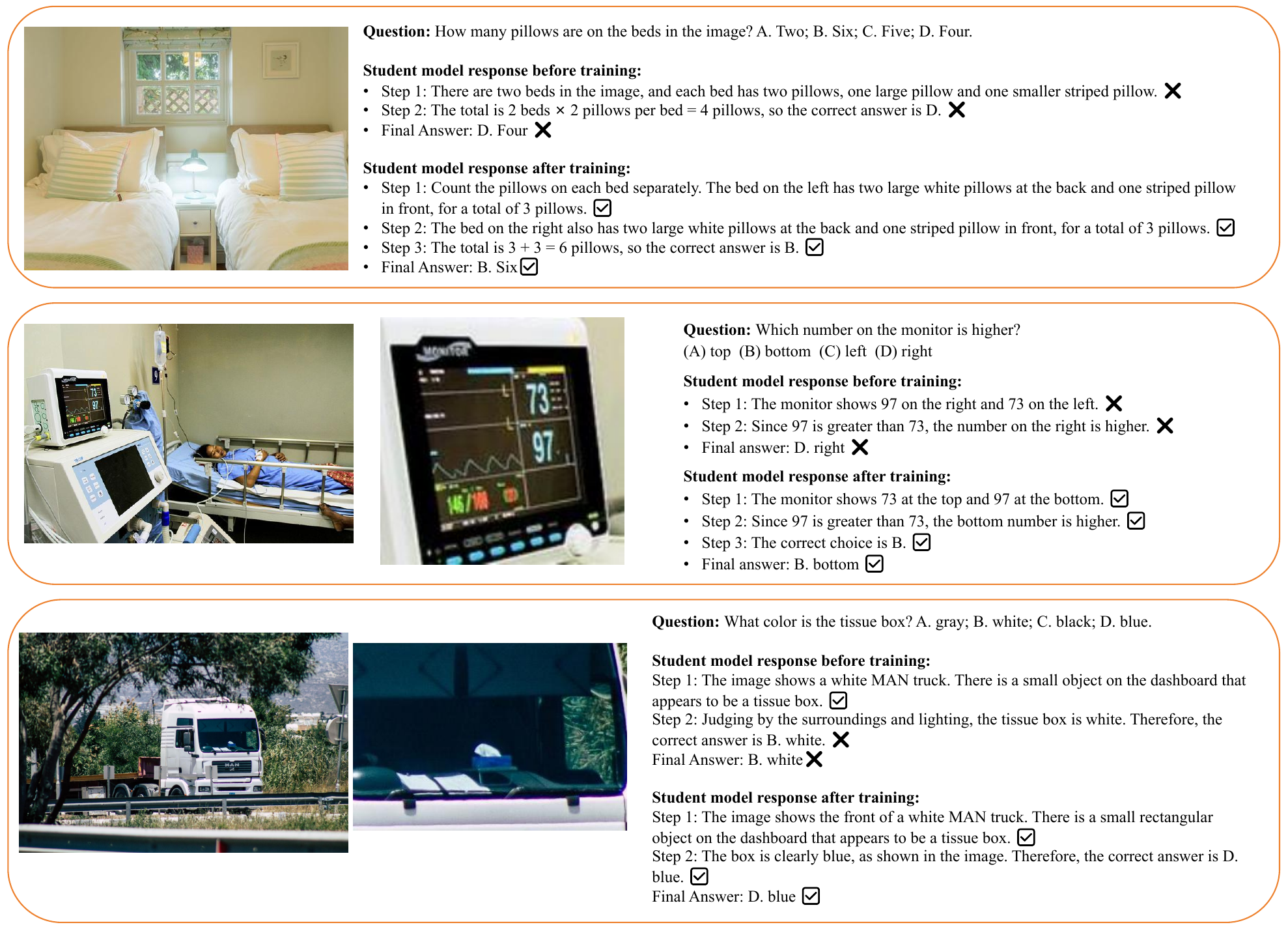}
\caption{Student model responses to fine-grained visual perception questions before and after CP-MOPD. In both settings, the student received only the original image and the question. The enlarged views of the monitor and tissue box are shown solely to help readers see the details.}
\label{fig-sample-vision}
\end{figure*}
To complement the quantitative results in the main text, this section presents examples illustrating two changes: how the model uses key evidence from the original image when given privileged visual information, and how the student model corrects errors in visual STEM reasoning and fine-grained perception after CP-MOPD distillation.

\subsection{The Role of Privileged Visual Information}

Figure~\ref{fig-sample-vc} compares the model's responses to three visual STEM questions with and without Visual Cue. By describing relevant objects and their relationships in the original image, Visual Cue helps the model determine which objects to count or which boundaries define a geometric region.
(1) \textbf{Dot counting.} The model initially counts only the dots inside the grid, overlooking the two dots in the first row that lie just outside the grid on the right. It therefore obtains 13 after adding the three dots specified in the question. The textual cue clarifies that the two dots outside the grid also belong to the first row. The model then counts 7 dots in the first row and 8 in the second after the addition, correcting the total to 15.
(2) \textbf{Visible wheel counting.} The model correctly counts six cars but assumes that all four wheels of each car are visible, giving a total of 24. The textual cue specifies that only two wheels are visible on each car, allowing the model to correct the total to $6\times2=12$.
(3) \textbf{Shaded area calculation.} The model initially identifies the entire $90^\circ$ sector as the shaded region. The textual cue clarifies that chord $AB$ and its corresponding arc bound the shaded region. The model then subtracts the area of triangle $OAB$ from the sector area to obtain a shaded area of $(\pi-2)\,\mathrm{cm}^2$. Multiplying by four, as the question asks, gives $(4\pi-8)\,\mathrm{cm}^2$.

Figure~\ref{fig-sample-vp} compares the model's responses to three fine-grained visual perception questions with and without Visual Pixel. Each question concerns a single visual attribute of a particular object. Visual Pixel crops and enlarges the relevant region, making the local detail that determines the answer easier to discern.
(1) \textbf{Traffic sign recognition.} From the original image, the model recognizes that the red circle and diagonal slash indicate a prohibition but misreads the arrow's direction. The enlarged crop shows that the black arrow points left, prompting the model to revise its answer from ``no right turn'' to ``no left turn.''
(2) \textbf{Lamp ornament recognition.} The model initially describes the ornament at the top of the lamp as spherical. The enlarged crop reveals several upward-pointing tips arranged symmetrically, allowing the model to recognize the ornament's crown-shaped outline.
(3) \textbf{Clothing color recognition.} The model initially assumes that the question refers to a blue vest worn by the person on the left and therefore answers blue. In the enlarged crop, it recognizes the garment in question as a green dress and revises its answer to green.

Both forms of privileged visual information are derived from the original image. Visual Cue provides a textual summary of the more abstract visual relationships relevant to the question, giving the model an important basis for its reasoning. Visual Pixel highlights a specific feature of the target by enlarging the relevant region, making that detail easier for the model to discern.

\subsection{Effects of CP-MOPD}

Figure~\ref{fig-sample-stem} compares the student model's responses to visual STEM questions before and after CP-MOPD distillation. After distillation, the student correctly reads the time on a digital clock, derives the slope of a line from the variables shown on the axes, and uses the labeled lengths in a geometric diagram to calculate the area of a sector.
(1) \textbf{Reading a digital clock.} Before distillation, the student correctly reads the minutes as 46 but misreads the second hour digit, 7, as 1, giving 11:46. After distillation, it correctly reads the two digits to the left of the colon as 17 and reports the time as 17:46.
(2) \textbf{Finding the slope of the money demand curve.} Before distillation, the student writes the correct money demand equation, $M=kPY$, but reverses the roles of the axes and obtains a slope of $kY$. After distillation, it identifies $M$ as the horizontal variable and $P$ as the vertical variable. It therefore rewrites the equation as $P=M/(kY)$ and obtains the slope of the plotted line as $\Delta P/\Delta M=1/(kY)$.
(3) \textbf{Calculating the area of a sector.} Before distillation, the student interprets the $10\,\mathrm{cm}$ label as the diameter of the cone's base. After distillation, it observes that the labeled segment extends from the center of the base to its circumference and correctly identifies it as the radius. The base circumference, which equals the sector's arc length, is therefore $20\pi\,\mathrm{cm}$. Using the sector radius of $24\,\mathrm{cm}$, the student obtains an area of $240\pi\,\mathrm{cm}^2$.

Figure~\ref{fig-sample-vision} compares the student model's responses to three fine-grained visual perception questions before and after CP-MOPD distillation. The questions ask the student to distinguish adjacent objects of the same type, associate numerical readings with their positions on a display, and identify the color of a small object.
(1) \textbf{Counting pillows.} Before distillation, the student counts one large pillow and one striped pillow on each bed, giving a total of 4. After distillation, it identifies two large white pillows at the back of each bed and one striped pillow in front, correcting the total across both beds to 6.
(2) \textbf{Comparing monitor readings.} Before distillation, the student correctly determines that $97>73$ but describes the readings as arranged horizontally and answers that the larger value is on the right. After distillation, it correctly reads 73 at the top and 97 at the bottom, concluding that the bottom reading is larger.
(3) \textbf{Identifying the color of a tissue box.} Before distillation, the student locates the tissue box on the truck's dashboard but infers from the surroundings and lighting that it is white. After distillation, it identifies the color of the small rectangular box itself and corrects its answer to blue.

These two sets of examples show that, after CP-MOPD distillation, the student can better understand abstract visual relationships and use them in its reasoning given only the original image and the question. It also perceives local details more accurately, allowing it to identify task-relevant objects and their attributes more reliably.
\end{document}